\documentclass[10pt,twocolumn,letterpaper]{article}

\usepackage[pagenumbers]{cvpr} 

\definecolor{cvprblue}{rgb}{0.21,0.49,0.74}
\usepackage{tabularx}
\usepackage{colortbl}
\usepackage{algorithm,algpseudocode}
\definecolor{tablegray}{gray}{0.92}
\usepackage[pagebackref,breaklinks,colorlinks,allcolors=cvprblue]{hyperref}
\AddToHook{cmd/maketitlesupplementary/after}{%
  \pdfstringdefDisableCommands{}}

\def\confName{CVPR}
\def\confYear{2027}

\definecolor{darkgreen}{rgb}{0, 0.75, 0}

\newcommand{\yzn}[1]{{\textcolor{purple}{\emph{Yu: #1}}}}
\newcommand{\suppreviewtable}{\patchcmd{\yzn}{Yu: }{}{}{}}

\newcommand{\para}[1]{\noindent\textbf{#1}}
\newcommand{\ours}{CoLa-WAM}
\newcommand{\oursL}{CoLa-WAM-L}
\newcommand{\oursB}{CoLa-WAM-B}
\newcommand{\oursS}{CoLa-WAM-S}

\title{CoLa-WAM: Learning Compact Task-Aware Latents\\ for Real-Time World Action Models}

\author{
    \textbf{Zhinan Yu}$^{*, 1}$\textbf{,} \textbf{Yuhang Huang}$^{1}$\textbf{,} \textbf{Yijie Tang}$^{1}$, \textbf{Xuan Lv}$^{1}$\textbf{,} \textbf{Zhiyuan Yu}$^{4}$\textbf{,} \textbf{Junyan Xu}$^{1}$\textbf{,} \textbf{Zheng Qin}$^{3}$\\ 
    \textbf{Jiazhao Zhang}$^{2}$\textbf{,} \textbf{Yongjun Wang}$^{1}$\textbf{,} \textbf{Renjiao Yi}$^{1}$\textbf{,} \textbf{Chenyang Zhu}$^{1}$\textbf{,} \textbf{Ruizhen Hu}$^{5}$\textbf{,} \textbf{Kai Xu}$^{6,\dagger}$ \\
    $^{1}$ National University of Defense Technology \quad
    $^{2}$ CFCS, Peking University \\
    $^{3}$ Defense Innovation Institute, Academy of Military Sciences \\
    $^{4}$ Wuhan University \quad
    $^{5}$ Shenzhen University \quad
    $^{6}$ Institute of AI for Industries, Chinese Academy of Sciences
}

\begin{document}
\makeatletter
\twocolumn[{\@maketitle \begin{minipage}{\textwidth}
    \centering
    \includegraphics[width=\textwidth]{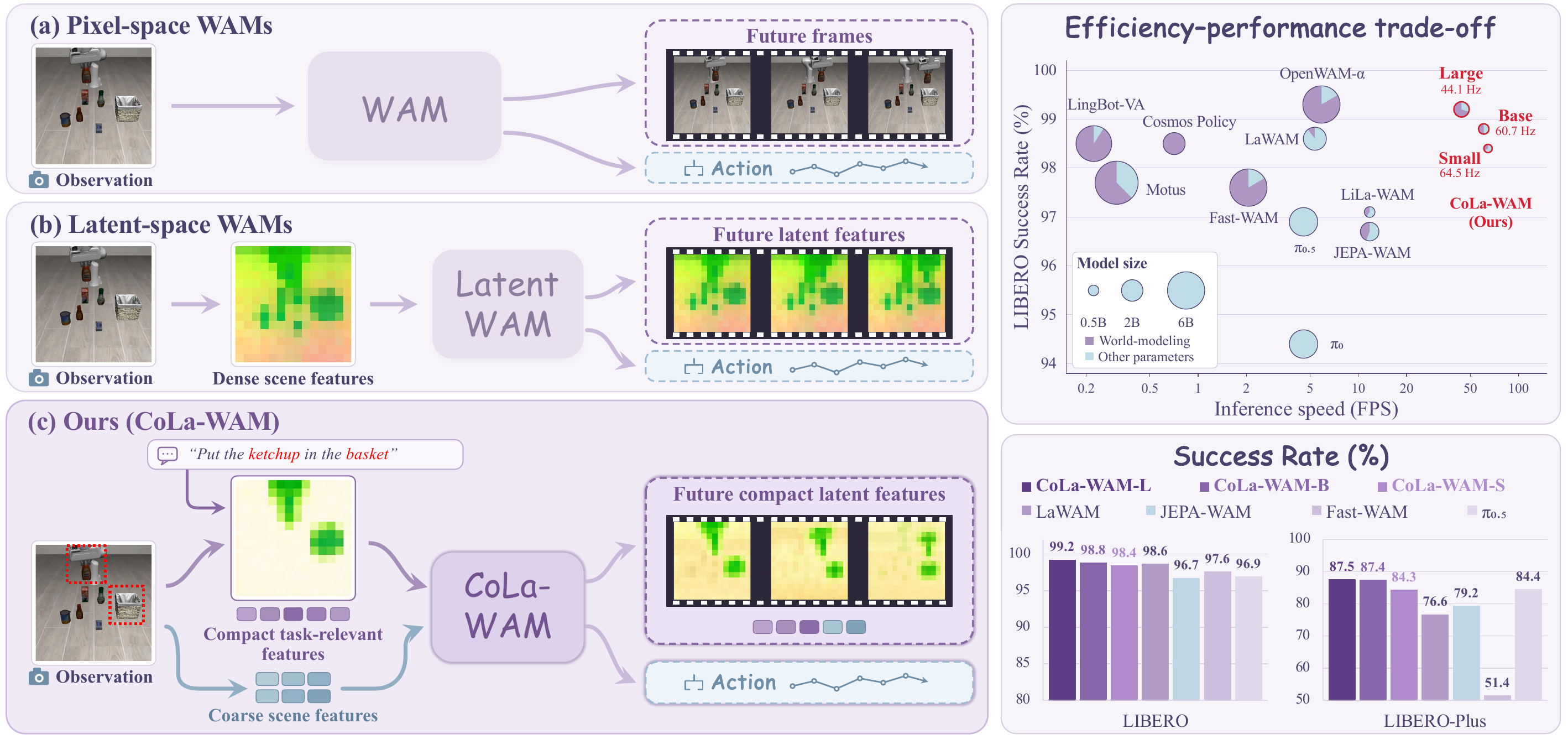}
    \captionsetup{hypcap=false}
    \captionof{figure}{\textbf{Comparison of representation paradigms for world action models.} 
    (a) Pixel-space WAMs predict future images, whereas (b) latent-space WAMs predict dense scene features. 
    (c) CoLa-WAM selectively aggregates task-relevant visual cues into a compact latent representation for predicting future latents and actions.
    The top-right plot compares LIBERO success rate and inference speed (marker size indicates model size); the bottom-right plot reports success rates on LIBERO and LIBERO-Plus.}
    \vspace{25pt}
    \label{fig:teaser}
\end{minipage}
}]
\thispagestyle{empty}
\makeatother
\begingroup
  \renewcommand{\thefootnote}{} 
  \footnotetext{$^{*}$ Equal Contribution. \quad $^{\dagger}$ Corresponding Authors.}
\endgroup
\begin{abstract}
World action models (WAMs) improve robotic action generation by jointly modeling future observations and actions, enabling policies to anticipate the consequences of their actions and act more robustly.
Pixel-space WAMs, however, incur high inference latency by synthesizing future frames, hindering real-time control. Recent latent-space WAMs avoid pixel-level synthesis by predicting in the feature space of pretrained visual foundation models, but their dense scene representations retain task-irrelevant information and remain costly to process because of their large token counts. To address these limitations, we present \ours{}, which learns a compact latent space that preserves task-aware information for future prediction and action generation.
\ours{} extracts object-centric features with DINOv3 and geometric features with Depth Anything 3, then uses language- and state-conditioned attention to aggregate them into compact latents. Historical features are also fused into the current latents to capture temporal dependencies across observations.
A Mixture-of-Transformers jointly predicts future latents and action chunks from these compact latents. 
Benefiting from compact latent prediction, \ours{} generates an action chunk at about 60\,Hz on a single RTX 4090D GPU, achieving real-time closed-loop inference without post-training distillation or quantization.
Furthermore, \ours{} achieves state-of-the-art performances on both the LIBERO and LIBERO-Plus benchmarks and substantially outperforms strong baselines in real-world evaluations.
\end{abstract}    
\section{Introduction}
\label{sec:intro}
Vision-language-action (VLA) models build on large-scale vision-language pretraining and have shown strong performance in robotic manipulation~\cite{brohan2023rt,kim2024openvla,black2024pi_0,intelligence2025pi_}. Despite this progress, most VLA policies map visual observations and language instructions directly to actions, without explicitly modeling task-aware scene dynamics and temporal structure.
World action models (WAMs)~\cite{ye2026world,bi2026motus,kim2026cosmos,li2026causal} address this limitation by jointly predicting future visual observations and actions. However, typical WAMs rely on iterative video generation to synthesize raw future frames, which incurs severe computational overhead and makes real-time closed-loop control difficult.

To overcome this latency barrier, recent latent-space WAMs shift future forecasting into the feature space of pretrained visual foundation models~\cite{huang2025ladi,chen2026lawam,lin2026jepa}, thereby bypassing redundant pixel-level prediction.
Nevertheless, these approaches still rely on dense, uncompressed feature maps that indiscriminately capture fine-grained details across the entire scene~\cite{oquab2023dinov2,simeoni2025dinov3,bardes2024revisiting}.
Because a large portion of these representations is irrelevant to the immediate task, the excessive number of visual tokens keeps both world dynamics modeling and action generation computationally heavy.
Consequently, moving to the latent space alone fails to achieve the efficiency required for real-time control, raising a fundamental question: \textit{how can a WAM distill only task-critical visual cues into a compact latent space that truly enables real-time manipulation?}

A key observation is that not all visual information is equally relevant to a given manipulation task.
Prior work has shown the importance of object-centric and geometric representations for manipulation. Object-centric features help identify task-aware entities, while geometric representations support spatial reasoning and action prediction~\cite{huang2025ladi,zhu2023learning,shridhar2023perceiver}.
These findings motivate a compact prediction space for world-action modeling that prioritizes task-aware object-centric and geometric cues while retaining coarse scene context for the broader spatial layout.
Operating in such a space can reduce the computational overhead of future prediction and facilitate action generation.

To this end, we present \textbf{\ours{}}, a WAM that learns \textbf{Co}mpact, task-aware \textbf{La}tent representations for future prediction and action generation. Fig.~\ref{fig:teaser} provides a high-level comparison of \ours{} with pixel-space and dense latent-space WAMs, and summarizes its efficiency and performance.
We use DINOv3~\cite{simeoni2025dinov3} and Depth Anything 3 (DA3)~\cite{lin2025depth} to extract object-centric and geometric visual features, respectively. Our Task-Aware Spatiotemporal Compression (TASC) module then transforms these dense features into compact spatiotemporal latents.
Spatially, TASC prioritizes visual features relevant to the language instruction and robot state, while retaining coarse-grained features that capture the overall scene layout. Temporally, it integrates features from prior observations into the current latents to capture dependencies across observations.
The resulting latents are fed to a Mixture-of-Transformers (MoT), which jointly predicts future latents and action chunks.

We evaluate \ours{} on LIBERO for standard manipulation and on LIBERO-Plus for robustness~\cite{liu2023libero,fei2026libero}, and further assess it in real-robot experiments.
With only 0.5B parameters (0.3B trainable + 0.2B frozen), \ours{} achieves state-of-the-art results on both benchmarks and substantially outperforms $\pi_{0.5}$ and Fast-WAM in real-robot evaluations under the same evaluation setting~\cite{yuan2026fast,intelligence2025pi_}.
On a single RTX 4090D GPU, it achieves an inference rate of about 60\,Hz without additional post-training distillation or quantization.
Together, these results demonstrate that compact, task-aware latents can support both strong manipulation performance and real-time inference.

In summary, our contributions are threefold:
\begin{itemize}
    \item We present \ours{}, a world action model that jointly predicts future latents and action chunks in a compact, task-aware latent space. Benefiting from the compact latents, \ours{} achieves real-time closed-loop inference without additional post-training distillation or quantization.
    \item We introduce Task-Aware Spatiotemporal Compression module, which combines language- and state-conditioned spatial aggregation with temporal fusion of historical visual features, producing compact spatiotemporal latents that preserve task-aware cues and coarse scene context.
    \item We demonstrate state-of-the-art performance on LIBERO and LIBERO-Plus and substantial gains over $\pi_{0.5}$ and Fast-WAM in real-robot evaluations, illustrating how compact, task-aware latents enables accurate manipulation while maintaining real-time inference.
\end{itemize}

\section{Related Works}
\label{sec:related}

\subsection{Vision-Language-Action Models}
Vision-language-action (VLA) models translate visual and linguistic understanding into executable robot actions, aiming to generalize across tasks and environments~\cite{brohan2023rt,kim2024openvla,black2024pi_0,intelligence2025pi_,bjorck2025gr00t}.
For direct action generation, RT-2~\cite{brohan2023rt} and OpenVLA~\cite{kim2024openvla} predict discrete action tokens, while Octo~\cite{team2024octo} and $\pi_0$~\cite{black2024pi_0} generate continuous action chunks through diffusion and flow matching, respectively.
A complementary line uses spatial affordances to guide control. RT-Affordance~\cite{nasiriany2411rt} conditions action generation on predicted affordance plans specifying key end-effector poses, while VoxPoser~\cite{huang2023voxposer} uses language-conditioned 3D value maps as objectives for trajectory optimization.
Inspired by this spatial grounding, we use language- and state-conditioned attention to compress task-aware features for efficient action generation.

\subsection{World Action Models}
World action models (WAMs) address the limited modeling of action consequences in reactive VLA policies by combining world prediction~\cite{huang2026paiworld} with action generation~\cite{ye2026world,bi2026motus,li2026causal}.
Existing approaches derive control from predicted videos or point trajectories~\cite{du2023learning,ko2024learning,wen2023any}, or jointly model future observations and actions, as in DreamZero~\cite{ye2026world} and related methods~\cite{wu2024unleashing,tian2025predictive,kim2026cosmos,bi2026motus,li2026causal}.
SA-WAM~\cite{gonzalez2026spatially} further incorporates depth prediction.
To reduce the inference cost of future prediction, Fast-WAM~\cite{yuan2026fast} skips future-video generation while retaining video supervision during training, whereas Faster-WAM~\cite{zhao2026faster} preserves future conditioning through sparse interactions and caching.
Our approach shifts world prediction to compact latent representations from pretrained visual encoders, using diffusion to model future changes in object-centric and geometric features.

\subsection{Latent World Action Models}
Latent world action models learn predictive dynamics in feature space without requiring pixel reconstruction~\cite{huang2025ladi,chen2026lawam,lyu2026lda}.
LaDi-WM~\cite{huang2025ladi} predicts interacting DINO and SigLIP features to iteratively refine actions, while LDA-1B~\cite{lyu2026lda} jointly models latent dynamics and actions through multimodal diffusion.
LaWAM~\cite{chen2026lawam} uses a latent-action-conditioned world model to generate visual subgoals that condition an action expert.
Recent work further explores spatial structure and compactness in predictive representations.
JEPA-WAM~\cite{lin2026jepa} preserves dense spatial structure and couples transition prediction with action conditioning through a shared predictor.
LiLa-WAM~\cite{yang2026lila} compresses visual features with learned queries, while ARPS~\cite{gu2026right} aggregates video-model features into compact action-relevant states supervised by future representations.
We compress complementary object-centric and geometric features into task-aware representations for world-action learning.

\section{Method}
\label{sec:method}
\begin{figure*}[t]
    \centering
    \includegraphics[width=\textwidth]{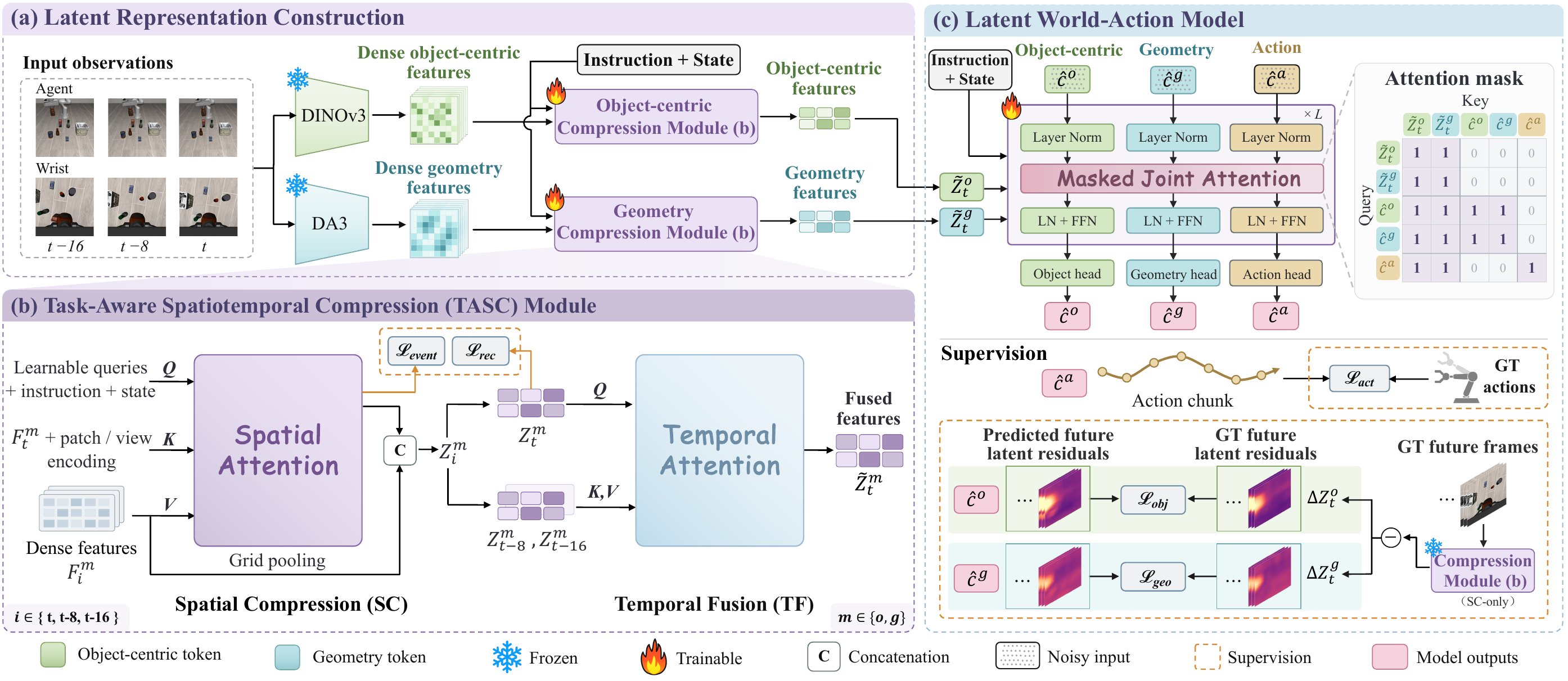}
    \vspace{-12pt}
    \caption{\textbf{Overview of our framework.}
    (a) Frozen DINOv3 and DA3 encoders extract object-centric and geometric features from multi-view observations.
    (b) Each compression module combines task-conditioned spatial compression with temporal fusion to construct compact visual representations.
    (c) A Mixture-of-Transformers jointly predicts future latent residuals and generates actions via structured attention.
    }
    \label{fig:pipeline}
    \vspace{-12pt}
\end{figure*}

\para{Problem Formulation.}
We consider robotic manipulation tasks in which a robot generates and executes a continuous action chunk conditioned on a language instruction and visual observations.
At control step $t$, the policy receives a language instruction $\ell$, proprioceptive state $s_t$, and multi-view observations $\mathcal{O}_t=\{I_{t+\delta}^{v}\}_{\delta\in\mathcal{H},\,v=1,\ldots,V}$, where $\mathcal{H}$ contains the current and selected past time offsets and $V$ is the number of cameras.
The policy predicts an $H$-step action chunk $A_t=(a_{t+1},\ldots,a_{t+H})$ to advance the task.
We learn $\pi_\theta(A_t\mid\mathcal{O}_t,\ell,s_t)$ from demonstrations, with additional supervision from future observations at $t+H$, which are available during training.

\para{Overview.}
As illustrated in Fig.~\ref{fig:pipeline}, \ours{} learns a task-aware latent representation for joint world-action modeling.
Frozen DINOv3~\cite{simeoni2025dinov3} and Depth Anything 3~\cite{lin2025depth} encoders extract object-centric and geometric features from current and historical observations.
The Task-Aware Spatiotemporal Compression module (Sec.~\ref{method:task}) compresses these features into a fixed number of visual tokens through language- and state-conditioned spatial aggregation followed by temporal fusion.
These tokens provide the visual context for Latent World-Action Modeling (Sec.~\ref{method:world}), where a Mixture-of-Transformers jointly denoises future latent residuals and action chunks.
We jointly train the compression module and the Mixture-of-Transformers using world prediction and action generation losses, with auxiliary feature reconstruction and event-region supervision (Sec.~\ref{method:training}).

\subsection{Task-Aware Spatiotemporal Compression}
\label{method:task}

We propose a compression module that integrates current and historical visual features into compact, task-aware representations for world-action modeling.

Given the observation $\mathcal O_t$, we use frozen DINOv3~\cite{simeoni2025dinov3} and Depth Anything 3~\cite{lin2025depth} encoders to extract object-centric and geometric features at each offset $\delta\in\mathcal H$ as
\vspace{-2pt}
\begin{equation}
\begin{aligned}
F_{t+\delta}^{\mathrm{o}} = f_{\mathrm{dino}}\!\left(\{I_{t+\delta}^v\}_{v=1}^{V}\right), F_{t+\delta}^{\mathrm{g}} = f_{\mathrm{da}}\!\left(\{I_{t+\delta}^v\}_{v=1}^{V}\right),
\end{aligned}
\label{eq:visual_features}
\vspace{-1pt}
\end{equation}
where $m\in\{\mathrm{o},\mathrm{g}\}$ indexes the object-centric and geometric streams.
At each observation time, each view contributes $N^m$ patch tokens with $d^m$ channels.
We denote the features of current and historical multi-view observations by $\{F_{t+\delta}^{m}\}_{\delta\in\mathcal H}$, where $F_{t+\delta}^{m}\in\mathbb{R}^{V\times N^m\times d^m}$.

Given this feature collection, our compression module produces a compact representation conditioned on the language instruction $\ell$ and robot state $s_t$ as
\begin{equation}
\vspace{-2pt}
\widetilde Z_t^m
=\mathcal C_\theta^m\!\left(
\{F_{t+\delta}^m\}_{\delta\in\mathcal H},\,\ell,\,s_t
\right),
\label{eq:spatiotemporal_compression}
\vspace{-1pt}
\end{equation}
where $\mathcal C_\theta^m$ denotes the compression module for stream $m$, and $\widetilde Z_t^m\in\mathbb{R}^{VK\times d}$ contains $K$ compact tokens per view with dimension $d$.
Each module first compresses the spatial features into scene-context and task-aware tokens, then integrates historical information into the current tokens.
The resulting representations provide a fixed-size visual context for subsequent world-action modeling.

\para{Spatial Compression.}
For a given observation time and camera view, let $F^m$ denote the corresponding features of stream $m$.
We compress these features into $K=K_c+K_r$ tokens.
Grid average pooling retains scene context in $K_c$ tokens, while task-aware attention produces $K_r$ task-aware tokens.
We concatenate the two token groups and project them to $d$ channels to obtain the compact feature
\begin{equation}
\vspace{-2pt}
Z^m=\operatorname{Proj}^m\!\left(
\operatorname{Concat}\!\left(\operatorname{Pool}(F^m),\,R^m F^m\right)
\right),
\label{eq:compact_latents}
\vspace{-1pt}
\end{equation}
where $R^m$ denotes the task-aware attention weights, and $\operatorname{Proj}^m(\cdot)$ combines fixed feature normalization with a linear projection, yielding $Z^m\in\mathbb{R}^{K\times d}$.

To condition aggregation on the task, an MLP $\phi^m$ maps the concatenated instruction embedding $e_\ell$ and robot state $s_t$ to a vector added to each learned query $q_k^m$.
The resulting queries attend to keys $\kappa_j^m$ computed from projected patch features, spatial positions, and camera identity, defining the attention weights
\begin{equation}
R_{kj}^m = \operatorname{softmax}_{j}\!\left(
\frac{(q_k^m+\phi^m(e_\ell,s_t))^\top\kappa_j^m}{\sqrt{d_q}}+B_{kj}^m
\right),
\label{eq:task_routing}
\end{equation}
where $k$ indexes the $K_r$ task-aware tokens and $j$ indexes the $N^m$ input patches.
The query and key dimension is $d_q$, and $B^m$ is a learnable spatial prior.
Each stream learns its own attention parameters.

\begin{figure}[t]
    \centering
    \includegraphics[width=\columnwidth]{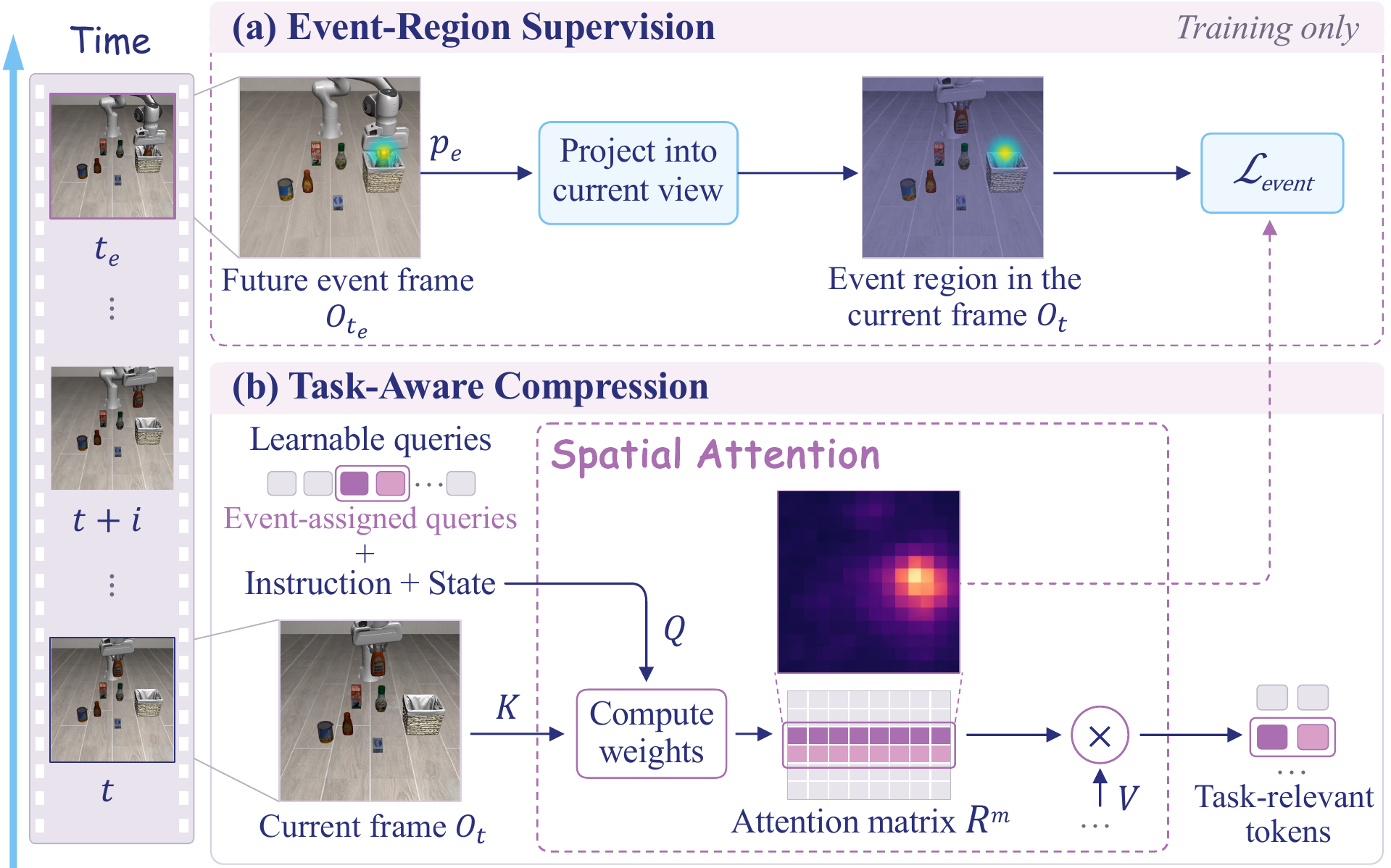}
    \vspace{-10pt}
    \caption{\textbf{Illustration of the event loss.}
    For each gripper event, the end-effector position is projected onto the current view to define an event region. The loss encourages the two task-relevant tokens assigned to the event to allocate attention to this region.}
    \label{fig:event_loss}
    \vspace{-14pt}
\end{figure}

During training, we supervise $R^m$ using gripper events from demonstrations.
For each valid next closing or opening event $e$, the end-effector position is projected into the current view to form a region mask $M_e^m$.
Let $\mathcal Q_e$ index the two task-aware tokens assigned to event $e$.
As illustrated in Fig.~\ref{fig:event_loss}, the event loss is defined as
\begin{equation}
\mathcal L_{\mathrm{event}}
=-\mathbb E\!\left[
\log\!\left(\frac{1}{2}\sum_{k\in\mathcal Q_e}\sum_j R_{kj}^m M_{e,j}^m\right)
\right].
\label{eq:event_supervision}
\end{equation}

To constrain information loss during spatial compression, a lightweight decoder $D^m$ reconstructs the normalized current encoder features from the spatially compressed tokens $Z_t^m$ and their geometric descriptors $\Lambda^m$, which encode each token's spatial center and coordinate variances.
Using $\operatorname{Norm}^m(\cdot)$ to denote feature normalization, we define the reconstruction loss as
\begin{equation}
\mathcal L_{\mathrm{rec}}
=\mathbb E\!\left[
\operatorname{MSE}\!\left(D^m(Z_t^m,\Lambda^m),\operatorname{Norm}^m(F_t^m)\right)
\right].
\label{eq:feature_reconstruction}
\end{equation}

\para{Temporal Fusion.}
Restoring the time indices and concatenating the $V$ views yields the compressed collection $\{Z_{t+\delta}^m\}_{\delta\in\mathcal H}$, with $Z_{t+\delta}^m\in\mathbb{R}^{VK\times d}$.
We fuse historical information into the current tokens $Z_t^m$.
The past tokens at offsets $\delta<0$ receive learned temporal embeddings and are concatenated into a memory $M_t^m$.
The current tokens query this memory through gated cross-attention
\begin{equation}
\widetilde Z_t^m=Z_t^m+\tanh(\gamma_m)\,\operatorname{Attn}_m(Z_t^m,M_t^m).
\label{eq:history_fusion}
\end{equation}
Here, attention uses layer-normalized current tokens as queries and memory tokens as keys and values, while the learned gate $\gamma_m$ controls the history contribution.
Unavailable observations are masked, and the output equals $Z_t^m$ when no valid history is available.
The fused representation $\widetilde Z_t^m\in\mathbb{R}^{VK\times d}$ preserves the current token count while incorporating temporal context.
The object-centric and geometric outputs serve as visual context tokens for subsequent world-action modeling.

\subsection{Latent World-Action Modeling}
\label{method:world}

We propose to utilize a Mixture-of-Transformers to jointly learn latent dynamics prediction and action generation through latent diffusion~\cite{huang2025ladi}.
Conditioned on the compact object-centric and geometric representations $\widetilde Z_t^{\mathrm{o}}$ and $\widetilde Z_t^{\mathrm{g}}$, the model denoises future latent residuals and action chunks using dedicated visual and action experts.
Structured attention integrates the two visual streams and provides their fused context to the action expert, allowing both prediction objectives to shape the shared visual representation.

\para{Prediction Targets.}
For each visual stream, we model the change from the current observation to the future observation at $t+H$.
We compress the future features using the current spatial aggregation weights and define the prediction target as
\begin{equation}
\Delta Z_t^m=Z_{t+H}^m-Z_t^m,
\label{eq:future_residual}
\end{equation}
where $Z_t^m$ is the current frame's spatially compressed feature before temporal fusion.
The action target is the normalized chunk $A_t$.
For a clean target $x\in\{\Delta Z_t^{\mathrm{o}},\Delta Z_t^{\mathrm{g}},A_t\}$, we construct its noisy counterpart as
\begin{equation}
\vspace{-3pt}
x_\tau=(1-\tau)x+\tau\epsilon,\qquad
\epsilon\sim\mathcal N(0,I).
\label{eq:latent_action_noising}
\end{equation}
The three targets use the same sampled noise level $\tau\in(0,1]$ and independent Gaussian noise.
The fused features $\widetilde Z_t^m$ serve as visual context tokens for both tasks and remain unnoised, with $\tau=0$.

\para{Mixture-of-Transformers.}
The Mixture-of-Transformers contains object-centric, geometric, and action experts, each with its own attention projections and feed-forward network.
The visual experts process the context tokens $\widetilde Z_t^m$ and noisy future residuals of their respective streams.
The action expert processes the noisy action chunk together with a token encoding the robot state $s_t$.

At each layer, masked joint attention allows action-token queries to read keys and values from both visual context streams and the action stream, enabling each action token to combine robot-state information with object-centric and geometric cues.
The object-centric and geometric context tokens also exchange information.
Meanwhile, noisy future-residual tokens from both streams serve as queries over a shared key--value set, which contains visual-context tokens from both streams and the same noisy future-residual tokens.
Each expert then processes its token updates through its own output projection and feed-forward network. The corresponding information flow is shown in the upper half of Fig.~\ref{fig:pipeline} (c).

Additionally, we condition each expert on the instruction embedding and noise level through adaptive layer normalization.
The visual experts additionally read instruction tokens through cross-attention.

\para{Denoising Objectives.}
Following the efficient diffusion paradigm \cite{huang2023simultaneous}, we parameterize each denoiser to predict $c=-x$.
Let $\widehat c^m$ and $\widehat c^{\mathrm a}$ denote the predicted terms for visual residuals and actions, respectively.
The action expert additionally predicts its sampled noise $\epsilon^{\mathrm a}$ through a separate output head, yielding $\widehat\epsilon^{\mathrm a}$.
We optimize the following objectives, computing the action MSE over valid entries:
\begin{align}
\mathcal L_{\mathrm{world}}
&=\sum_{m\in\{\mathrm{o},\mathrm{g}\}}
\mathbb E\!\left[
\operatorname{MSE}\!\left(\widehat c^m,-\Delta Z_t^m\right)
\right],
\label{eq:world_loss}\\
\mathcal L_{\mathrm{action}}
&=\mathbb E\big[
\operatorname{MSE}\!\left(\widehat c^{\mathrm a},-A_t\right)
+\operatorname{MSE}\!\left(\widehat\epsilon^{\mathrm a},\epsilon^{\mathrm a}\right)
\big].
\label{eq:action_loss}
\end{align}

\subsection{Joint Optimization and Deployment}
\label{method:training}

\para{Joint Optimization.}
We jointly optimize the compression module, reconstruction decoders, and Mixture-of-Transformers while keeping the pretrained visual and language encoders frozen.
The overall objective combines action generation, future latent prediction, feature reconstruction, and event-region supervision
\vspace{-3pt}
\begin{equation}
\begin{aligned}
\mathcal L
&=\mathcal L_{\mathrm{action}}
+\lambda_1\mathcal L_{\mathrm{world}}+\lambda_2\mathcal L_{\mathrm{rec}}
+\lambda_3\mathcal L_{\mathrm{event}}.
\end{aligned}
\vspace{-2pt}
\label{eq:joint_objective}
\end{equation}
We set $\lambda_1=0.1$, $\lambda_2=0.1$, and $\lambda_3=0.02$.

\para{Deployment.}
The attention mask keeps the visual context independent of noisy future and action tokens, with its noise level fixed at zero.
For each planning step, we construct the visual context and process it through the two visual experts once, caching its keys and values at every Mixture-of-Transformers layer.
We then initialize an action chunk from Gaussian noise and iteratively denoise it with the action expert, reusing the cached visual keys and values at every step.
Future residual tokens and reconstruction decoders are omitted from this process.
We execute the leading portion of the predicted chunk and rebuild the visual context and cache when replanning with new observations.

\section{Experiments}
\label{sec:experiments}

\begin{table*}[t]
  \centering
  \caption{\textbf{Success rates (\%) on LIBERO~\cite{liu2023libero}.} The best result in each column is in \textbf{bold}, and the second best is \underline{underlined}. 
  Methods marked with $\dagger$ are timed on our RTX 4090 D.}
  \vspace{-3pt}
  \label{tab:libero}
  \footnotesize
  \renewcommand{\arraystretch}{0.9}
  \setlength{\tabcolsep}{4pt}
  \begin{tabularx}{\textwidth}{l*{2}{>{\hsize=1.2\hsize\centering\arraybackslash}X}*{5}{>{\hsize=0.92\hsize\centering\arraybackslash}X}}
    \toprule
    \textbf{Method} & \textbf{Params (B)} & \textbf{Latency (ms)} & \textbf{Spatial} & \textbf{Object} & \textbf{Goal} & \textbf{Long} & \textbf{Avg.} \\
    \midrule
    \rowcolor{tablegray}\multicolumn{8}{c}{\textit{Vision-Language-Action Models}} \\
    \textbf{ResVLA}~\cite{zhong2026noise} & 2 & \underline{62}$^{\dagger}$ & 96.0 & \textbf{100.0} & 97.4 & 92.8 & 96.6 \\
    \textbf{OpenVLA-OFT}~\cite{kim2025fine} & 7 & 99$^{\dagger}$ & 97.6 & 98.4 & 97.9 & 94.5 & 97.1 \\
    \textbf{\boldmath$\pi_0$}~\cite{black2024pi_0} & 3.5 & 220 & 98.0 & 96.8 & 94.4 & 88.4 & 94.4 \\
    \textbf{\boldmath$\pi_{0.5}$}~\cite{intelligence2025pi_} & 3.5 & 220 & 98.8 & 98.2 & 98.0 & 92.4 & 96.9 \\
    \textbf{GR00T-N1.6}~\cite{bjorck2025gr00t} & 3.3 & 259 & 97.7 & 98.5 & 97.5 & 94.4 & 97.0 \\
    \midrule
    \rowcolor{tablegray}\multicolumn{8}{c}{\textit{World action models in pixel space}} \\
    \textbf{F1}~\cite{lv2025f1} & 4 & 399 & 98.2 & 97.8 & 95.4 & 91.3 & 95.7 \\
    \textbf{Motus}~\cite{bi2026motus} & 8 & 3231 & 96.8 & \underline{99.8} & 96.6 & \underline{97.6} & 97.7 \\
    \textbf{Cosmos Policy}~\cite{kim2026cosmos} & 2.1 & 1413 & 98.1 & \textbf{100.0} & 98.2 & \underline{97.6} & 98.5 \\
    \textbf{LingBot-VA}~\cite{li2026causal} & 5.5 & 4482 & 98.5 & 99.6 & 97.2 & \textbf{98.5} & 98.5 \\
    \textbf{Fast-WAM}~\cite{yuan2026fast} & 6 & 486 & 98.2 & \textbf{100.0} & 97.0 & 95.2 & 97.6 \\
    \midrule
    \rowcolor{tablegray}\multicolumn{8}{c}{\textit{World action models in latent space}} \\
    \textbf{JEPA-WAM}~\cite{lin2026jepa} & 0.5 & 76$^{\dagger}$ & 95.6 & 99.4 & 97.2 & 94.6 & 96.7 \\
    \textbf{LiLa-WAM}~\cite{yang2026lila} & 0.5 & 85 & 98.0 & 98.8 & 97.2 & 94.2 & 97.1 \\
    \textbf{\boldmath$\pi_{0.5}$ + JEPA objective}~\cite{lin2026jepa} & 3 & 78$^{\dagger}$ & \underline{99.0} & 98.0 & 97.6 & 96.4 & 97.8 \\
    \textbf{LaWAM}~\cite{chen2026lawam} & 2.3 & 187 & \textbf{99.4} & 99.6 & \underline{98.4} & 97.0 & \underline{98.6} \\
    \midrule
    \textbf{\oursB{} (ours)} & 0.5 & \textbf{16.5}$^{\dagger}$ & \textbf{99.4} & \textbf{100.0} & \textbf{98.8} & 97.0 & \textbf{98.8} \\
    \bottomrule
  \end{tabularx}
  \vspace{-10pt}
\end{table*}

\subsection{Experimental Setup}
\label{ex:setup}

\para{Benchmarks.}
We conduct experiments on two public robotic manipulation benchmarks, LIBERO~\cite{liu2023libero} and {\spaceskip=.25em plus .12em minus .12em\relax LIBERO-Plus~\cite{fei2026libero}.
(1) \textbf{LIBERO} consists of four task suites,} namely Spatial, Object, Goal and Long, each containing 10 tasks with 500 demonstrations and 50 evaluation episodes per task.
Following prior work~\cite{chen2026lawam}, we train \ours{} on all four suites and report the success rate for each suite and the average over all suites.
(2) \textbf{LIBERO-Plus} extends LIBERO by introducing seven categoreis of perturbations, including camera viewpoints, robot initial states, language instructions, lighting conditions, background objects, sensor noise, and object layouts.
Following prior work~\cite{lin2026jepa}, we evaluate the zero-shot generalization of \ours{} on 10030 LIBERO-Plus instances by directly applying the model trained on LIBERO without any fine-tuning.

\para{Implementation Details.}
On LIBERO, we evaluate all 40 tasks with the 50 official initial states per task, giving 2,000 episodes under a single evaluation seed.
The policy predicts a 16-step action chunk and executes the first 8 actions before replanning.
On LIBERO-Plus, we run one episode from the first official initial state of each of the 10,030 variants.
Baseline success rates are taken from the tables reported in LaWAM~\cite{chen2026lawam}, OpenWAM-$\alpha$~\cite{wang2026openwam}, and JEPA-WAM~\cite{lin2026jepa}. More details can be found in the supplementary material.

\subsection{Quantitative Results}
\label{ex:quantitative}

\para{Standard LIBERO.}
We first evaluate \ours{} on the four standard LIBERO suites.
As shown in Tab.~\ref{tab:libero}, \ours{} achieves the highest average success rate of 98.8\% with only 0.5B parameters, outperforming much larger models in each category, such as OpenVLA-OFT, Motus, and LaWAM.
It obtains the best results on Spatial, Object, and Goal, and remains comparable to the strongest baselines on Long.
These results indicate that the compact task-aware latents, compressed from object-centric and geometric features, retain sufficient information to guide action chunk generation.

\begin{table*}[t]
  \centering
  \caption{\textbf{Success rates (\%) on LIBERO-Plus~\cite{fei2026libero} under seven perturbation categories.} Best and second-best success rates are \textbf{bold} and \underline{underlined}.
  $\dagger$ denotes our RTX 4090 D measurements.}
  \vspace{-3pt}
  \label{tab:libero-plus}
  \footnotesize
  \renewcommand{\arraystretch}{0.9}
  \setlength{\tabcolsep}{1pt}
  \begin{tabularx}{\textwidth}{l>{\hsize=1.1\hsize\centering\arraybackslash}X@{\hspace{10pt}}>{\hsize=1.25\hsize\centering\arraybackslash}X>{\hsize=0.9\hsize\centering\arraybackslash}X>{\hsize=0.9\hsize\centering\arraybackslash}X>{\hsize=1.15\hsize\centering\arraybackslash}X>{\hsize=1.0\hsize\centering\arraybackslash}X>{\hsize=1.2\hsize\centering\arraybackslash}X>{\hsize=0.8\hsize\centering\arraybackslash}X>{\hsize=0.85\hsize\centering\arraybackslash}X>{\hsize=0.85\hsize\centering\arraybackslash}X}
    \toprule
    \textbf{Method} & \shortstack{\textbf{Params}\textbf{(B)}} & \shortstack{\textbf{Latency}\textbf{(ms)}} & \textbf{Cam.} & \textbf{Rob.} & \textbf{Lang.} & \textbf{Lit.} & \textbf{Back.} & \textbf{Noi.} & \textbf{Lay.} & \textbf{Avg.} \\
    \midrule
    \rowcolor{tablegray}\multicolumn{11}{c}{\textit{Vision-Language-Action Models}} \\
    \textbf{\boldmath$\pi_0$}~\cite{black2024pi_0} & 3.5 & 220 & 13.8 & 6.0 & 58.8 & 85.0 & 81.4 & 79.0 & 68.9 & 53.6 \\
    \textbf{VLA-Adapter}~\cite{wang2026vla} & 0.5 & 33$^{\dagger}$ & 36.2 & 37.9 & 74.6 & 70.6 & 76.1 & 58.0 & 69.7 & 60.4 \\
    \textbf{OpenVLA-OFT}~\cite{kim2025fine} & 7 & 99$^{\dagger}$ & 56.4 & 31.9 & 79.5 & 88.7 & 93.3 & 75.8 & 74.2 & 69.6 \\
    \textbf{StarVLA}~\cite{community2026starvla} & -- & -- & 52.5 & 49.8 & 88.5 & 95.7 & 95.7 & 73.0 & 76.9 & 74.1 \\
    \textbf{RoVLA}~\cite{luo2026rovla} & 2 & -- & 58.4 & 36.3 & \underline{92.9} & 95.6 & 95.0 & 80.9 & 73.0 & 76.0 \\
    \textbf{ResVLA}~\cite{zhong2026noise} & 2 & 62$^{\dagger}$ & 49.8 & 59.9 & 88.5 & 90.5 & 94.9 & 76.8 & 79.0 & 77.1 \\
    \textbf{PokeVLA}~\cite{zheng2026pokevla} & 0.5 & -- & \underline{84.7} & 46.1 & 84.8 & 94.6 & 82.6 & 89.8 & 77.2 & 80.0 \\
    \textbf{ABot-M0}~\cite{yang2026abot} & 4 & 85$^{\dagger}$ & 60.4 & 67.9 & 86.4 & 96.2 & 91.6 & 86.4 & 82.6 & 80.5 \\
    \textbf{\boldmath$\pi_{0.5}$}~\cite{intelligence2025pi_} & 3.5 & 220 & 78.4 & 73.6 & 80.8 & 96.2 & 94.1 & 89.0 & 84.5 & 84.4 \\
    \textbf{ACoT-VLA}~\cite{zhong2026acot} & 3.8 & 112 & 72.6 & \underline{82.6} & 87.5 & 97.7 & \textbf{96.5} & 87.8 & 88.1 & \underline{86.6} \\
    \textbf{VLA-JEPA}~\cite{sun2026vla} & 2 & 49$^{\dagger}$ & 63.3 & 67.1 & 85.4 & 95.6 & 93.6 & 66.3 & 85.1 & 79.5 \\
    \midrule
    \rowcolor{tablegray}\multicolumn{11}{c}{\textit{World action models in pixel space}} \\
    \textbf{Fast-WAM}~\cite{yuan2026fast} & 6 & 486 & 16.4 & 44.5 & 68.9 & 78.2 & 53.7 & 37.7 & 60.7 & 51.5 \\
    \textbf{\boldmath OpenWAM-$\alpha$}~\cite{wang2026openwam} & 6 & 170 & 33.8 & 76.1 & 88.0 & 97.0 & 87.1 & 39.8 & 77.5 & 69.2 \\
    \textbf{Cosmos Policy}~\cite{kim2026cosmos} & 2.1 & 1413 & 75.8 & 63.3 & 81.7 & 96.5 & 88.9 & 92.7 & 82.2 & 82.2 \\
    \textbf{ImageWAM}~\cite{zhang2026imagewam} & 4 & 184$^{\dagger}$ & 80.8 & 50.3 & 91.4 & \textbf{98.1} & 85.5 & \underline{93.8} & 80.5 & 83.1 \\
    \textbf{ABot-M0.5}~\cite{chen2026abot} & 5 & -- & 70.5 & \textbf{87.4} & 88.6 & 94.0 & 89.7 & 75.5 & 85.2 & 83.4 \\
    \midrule
    \rowcolor{tablegray}\multicolumn{11}{c}{\textit{World action models in latent space}} \\
    \textbf{JEPA-WAM}~\cite{lin2026jepa} & 0.5 & 76$^{\dagger}$ & 79.2 & 59.2 & 68.2 & 93.3 & 94.6 & 83.6 & 76.1 & 79.2 \\
    \textbf{Being-H0.7}~\cite{luo2026being} & 3 & -- & 82.0 & 59.0 & 82.8 & \underline{97.8} & 90.0 & 93.5 & \textbf{88.5} & 82.1 \\
    \textbf{\boldmath$\pi_{0.5}$ + JEPA objective}~\cite{lin2026jepa} & 3 & 78$^{\dagger}$ & 66.0 & 82.0 & 86.5 & 96.8 & \underline{96.0} & 88.3 & \underline{88.3} & 86.3 \\
    \midrule
    \textbf{\oursB{} (ours)} & 0.5 & \textbf{16.5}$^{\dagger}$ & \textbf{97.9} & 61.9 & \textbf{96.5} & 96.3 & 82.2 & \textbf{98.5} & 78.6 & \textbf{87.4} \\
    \bottomrule
  \end{tabularx}
  \vspace{-7pt}
\end{table*}

\para{LIBERO-Plus.}
We next evaluate the zero-shot generalization of \ours{} on LIBERO-Plus, directly applying the policy trained on LIBERO without fine-tuning.
As shown in Tab.~\ref{tab:libero-plus}, \ours{} achieves the highest average success rate of 87.4\%, outperforming strong baselines such as ACoT-VLA and $\pi_{0.5}$ + JEPA objective.
It also obtains the best results under camera viewpoint, language and sensor noise perturbations.
We attribute this to how our latents are constructed.
The frozen DINOv3 and Depth Anything 3 encoders provide object-centric and geometric features that are robust to low-level appearance changes.
TASC then focuses the latents on the objects and regions relevant to the instruction.
As a result, perturbations to task-irrelevant visual content have limited influence on action generation.
These results demonstrate that our task-relevant latents retain sufficient information for action generation while preserving manipulation-relevant features, which generalize well across diverse visual shifts.

\para{Latency Analysis.}
Tab.~\ref{tab:libero} and Tab.~\ref{tab:libero-plus} also report the inference latency per action chunk together with the model size.
World action models in pixel space are the slowest, since most of them predict future frames with large generative backbones of 2B to 8B parameters.
Cosmos Policy, Motus and LingBot-VA need 1.4 to 4.5 seconds per chunk, and even Fast-WAM, which skips future-video generation at inference, still runs a 6B backbone and needs 486\,ms.
Latent-space methods avoid pixel synthesis and are considerably faster.
LaWAM needs 187\,ms with 2.3B parameters, and JEPA-WAM needs 76\,ms with 0.5B parameters.
\ours{} further reduces the latency to 16.5\,ms, about 4.6 times faster than JEPA-WAM at the same model size and 11 times faster than LaWAM.
We attribute this speedup to the compact latents produced by TASC.
Instead of processing dense features of the whole scene, \ours{} compresses the object-centric and geometric features of all views and frames into a small set of task-aware tokens, about 21$\times$ fewer than the input patch tokens.
Together with the high success rates, this shows that a small set of task-aware latents is sufficient for accurate world-action modeling at a much lower inference cost.

\begin{figure}[t]
    \centering
    \includegraphics[width=\columnwidth]{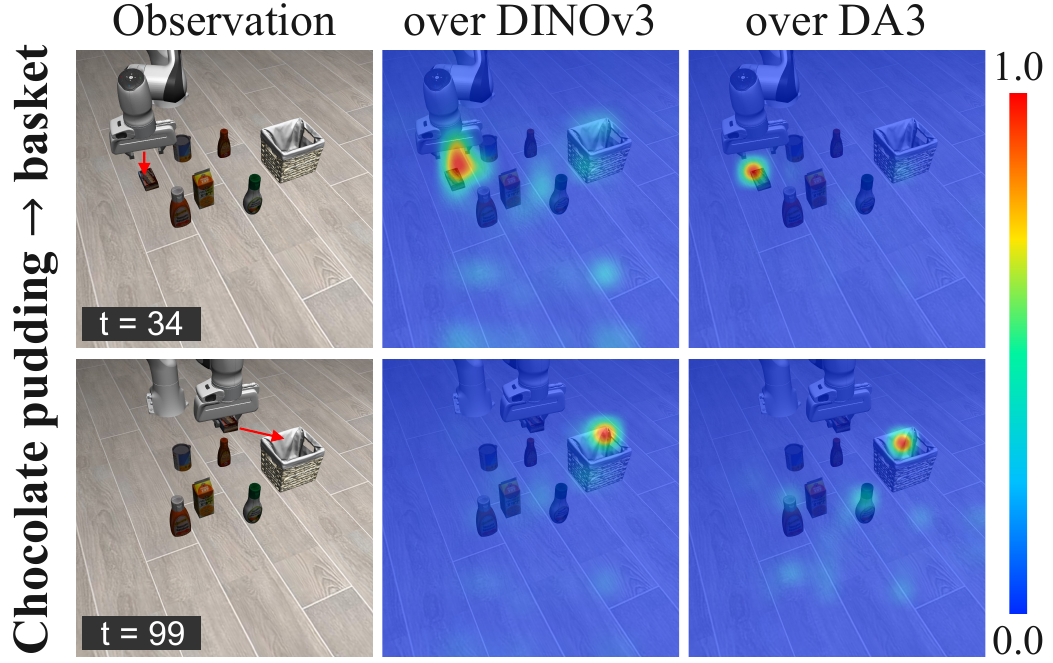}
    \vspace{-10pt}
    \caption{\textbf{Action tokens attention map.} Rows show the pre-grasp and transport stages; columns show the input observation, the attention map of the action tokens over the DINOv3 and Depth Anything~3 features respectively.}
    \label{fig:qualitative_attention}
    \vspace{-12pt}
\end{figure}

\subsection{Ablation Study}
\label{ex:ablation}
We conduct controlled ablations on LIBERO-Plus to analyze three key design choices of \ours{}: the model capacity, the visual representation, and the task-aware compression strategy.
All variants follow the same training setup, with category-wise results reported in Tab.~\ref{tab:ablation-plus}.

\para{Scaling Model Capacity.}
We first ablate the model capacity of \ours{}.
Increasing the capacity from 0.3B to 0.5B raises the average success rate from 84.3\% to 87.4\% while adding only 1\,ms per action chunk, with the largest gains under robot initial-state and background perturbations.
Further scaling to 1.0B brings only a marginal gain but increases the latency by about 38\%. We therefore adopt the 0.5B model as the better accuracy-latency trade-off.
\begin{table}[t]
  \centering
  \caption{\textbf{Category-wise ablation on LIBERO-Plus.} Lat.: compiled latency (ms).}
  \vspace{-3pt}
  \label{tab:ablation-plus}
  \footnotesize
  \renewcommand{\arraystretch}{0.9}
  \setlength{\tabcolsep}{0.5pt}
  \begin{tabularx}{\columnwidth}{@{}l>{\hsize=0.8\hsize\centering\arraybackslash}X*{8}{>{\hsize=1.025\hsize\centering\arraybackslash}X}@{}}
    \toprule
    Method & Lat. & Cam. & Rob. & Lang. & Lit. & Back. & Noi. & Lay. & Avg. \\
    \midrule
    \rowcolor{tablegray}\multicolumn{10}{l}{\textit{Model capacity} } \\
    \oursS{} (0.3B) & 15.5 & 96.3 & 54.6 & 95.3 & 91.3 & 76.5 & 98.6 & 76.0 & 84.3 \\
    \oursL{} (1.0B) & 22.7 & 95.9 & 63.5 & 96.4 & 96.1 & 85.6 & 97.2 & 79.0 & 87.5 \\
    \midrule
    \rowcolor{tablegray}\multicolumn{10}{l}{\textit{Visual representation}} \\
    DINOv3 only & -- & 97.2 & 57.8 & 96.0 & 94.7 & 85.0 & 97.8 & 77.9 & 86.5 \\
    DA3 only & -- & 86.7 & 57.0 & 95.4 & 95.1 & 90.9 & 95.0 & 75.8 & 84.5 \\
    DINOv3 + SigLIP & -- & 97.1 & 58.7 & 96.4 & 96.6 & 84.3 & 97.4 & 78.5 & 86.8 \\
    \midrule
    \rowcolor{tablegray}\multicolumn{10}{l}{\textit{Compression strategy}} \\
    w/o compression & 60.3 & 92.1 & 52.1 & 92.9 & 95.0 & 67.4 & 95.4 & 76.7 & 81.9 \\
    w/o learnable queries & -- & 93.9 & 51.0 & 92.0 & 95.0 & 73.1 & 95.7 & 74.0 & 82.1 \\
    w/o event loss & -- & 90.6 & 49.1 & 91.2 & 94.5 & 70.4 & 94.3 & 75.7 & 80.8 \\
    w/o rec.\,\&\,event & -- & 91.1 & 47.5 & 92.1 & 94.7 & 70.1 & 93.5 & 74.0 & 80.5 \\
    \midrule
    \rowcolor[rgb]{0.92,0.92,1.0}
    \oursB{} (0.5B) & 16.5 & 97.9 & 61.9 & 96.5 & 96.3 & 82.2 & 98.5 & 78.6 & 87.4 \\
    \bottomrule
  \end{tabularx}
  \vspace{-12pt}
\end{table}

\para{Visual Representations.}
Using DINOv3 or Depth Anything 3 alone yields average success rates of 86.5\% and 84.5\%, respectively, below the 87.4\% achieved by their combination. Replacing DA3 with SigLIP reaches 86.8\%, showing that DINOv3 and DA3 provide complementary features and form the strongest tested pair.

\begin{figure*}[!t]
    \centering
    \includegraphics[width=0.97\textwidth]{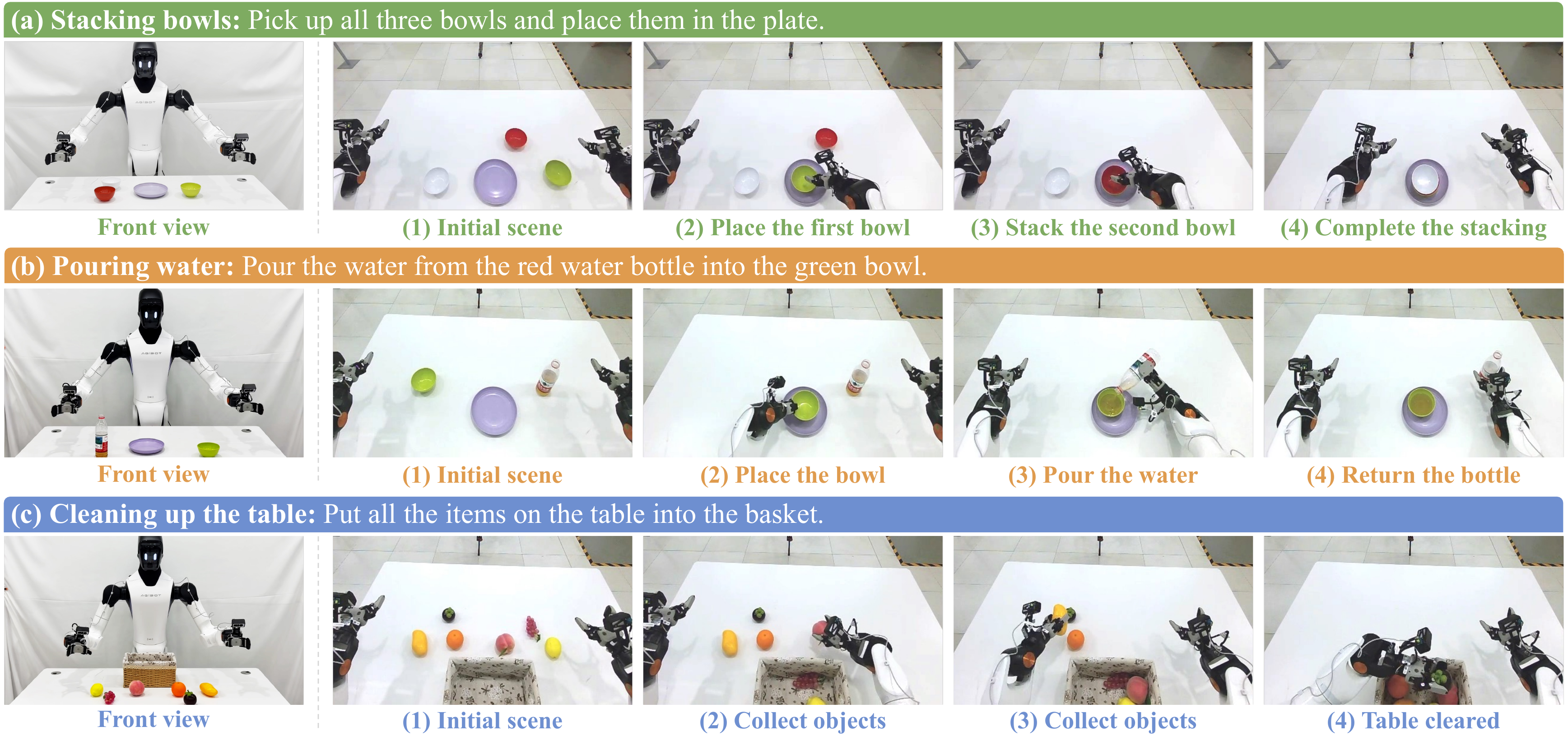}
    \vspace{-5pt}
    \caption{\textbf{Real-robot experiments of \ours{}.} (a) stack bowls, (b) pour water, and (c) clean up the table.}
    \label{fig:realrobot}
    \vspace{-10pt}
\end{figure*}

\para{Task-Aware Compression.}
Removing the compression module or learnable queries yields average success rates of 81.9\% and 82.1\% respectively, compared with 87.4\% for the full model. This highlights the advantage of a task-aware compact latent space for filtering irrelevant visual content.
Removing the event loss lowers the average to 80.8\%, a 6.6\% drop that underscores its role in guiding attention toward task-relevant regions.
Removing reconstruction as well lowers it slightly further to 80.5\%, suggesting a modest additional contribution from feature reconstruction.
\subsection{Qualitative Results}
\label{ex:qualitative}

Fig.~\ref{fig:qualitative_attention} visualizes the attention maps of the action tokens.
The visualization uses the model trained on LIBERO and tested without fine-tuning on the camera-viewpoint variants of LIBERO-Plus, where the camera pose differs from all training demonstrations.
Despite the unseen viewpoints, the attention of the action tokens concentrates on the object to be manipulated before grasping and on its placement location during transport.
This indicates that our compressed latents capture task-relevant cues, namely the manipulated object and its destination, and that the action tokens attend to the cue needed at the current stage of the task.
More examples are shown in the supplementary material.

\subsection{Real-World Evaluation}
\label{ex:realworld}
\begin{table}[t]
  \centering
  \caption{\textbf{Real-world success rates (\%).} Entries show success rate(successful trials / total trials). Best Rates in \textbf{Bold}.}
  \vspace{-3pt}
  \label{tab:realworld}
  \footnotesize
  \renewcommand{\arraystretch}{0.86}
  \setlength{\tabcolsep}{2pt}
  \begin{tabularx}{\columnwidth}{l*{3}{>{\centering\arraybackslash}X}}
    \toprule
    Method & Stack bowls & Pour water & Clean table \\
    \midrule
    $\pi_{0.5}$~\cite{intelligence2025pi_} & 60$\%$ (12 / 20) & 40$\%$ (8 / 20) & 80$\%$ (16 / 20) \\
    Fast-WAM~\cite{yuan2026fast}                    & 45$\%$ (9 / 20) & 30$\%$ (6 / 20) & 70$\%$ (14 / 20) \\
    \midrule
    \rowcolor[rgb]{0.92,0.92,1.0}
    \ours{}                                     & \textbf{80$\%$ (16 / 20)} & \textbf{60$\%$ (12 / 20)} & \textbf{90$\%$ (18 / 20)} \\
    \bottomrule
  \end{tabularx}
  \vspace{-12pt}
\end{table}

\para{Setup.}
We further evaluate \ours{} on a bimanual robot with three cameras.
We consider three tasks shown in Fig.~\ref{fig:realrobot}, namely stacking bowls, pouring water, and cleaning up the table.
We collect 50 demonstrations for each task and train a single model on all three tasks.
\ours{}, $\pi_{0.5}$, and Fast-WAM are trained on the same data, and each is evaluated for 20 trials per task from the same initial states.

\para{Results.}
As shown in Tab.~\ref{tab:realworld}, Fast-WAM performs slightly worse than $\pi_{0.5}$ on all three tasks.
\ours{} achieves the best success rate on stacking bowls.
On pouring water and cleaning up the table, \ours{} is also slightly better than $\pi_{0.5}$.
These results show that \ours{} also performs well on a real bimanual robot.

\section{Conclusion}
\label{sec:conclusion}

We presented \ours{}, a world action model that operates in a compact, task-aware latent space.
\ours{} extracts object-centric features with DINOv3 and geometric features with Depth Anything 3.
It then compresses these dense features into a small set of latents.
The compression keeps the cues relevant to the instruction and robot state, retains coarse scene context, and fuses historical observations.
A Mixture-of-Transformers jointly predicts future latents and action chunks from these latents.
\ours{} achieves state-of-the-art results on LIBERO and LIBERO-Plus and outperforms $\pi_{0.5}$ and Fast-WAM on a real robot.
It also runs at about 60\,Hz on a single RTX 4090D GPU, without post-training distillation or quantization.

\para{Limitations.}
\ours{} has not yet been pretrained on large-scale data across different embodiments.
As a result, a single model cannot yet generalize across multiple embodiments.
In addition, \ours{} cannot yet reliably model fine-grained deformable objects.
We will explore cross-embodiment pretraining and fine-grained deformable object modeling in future work.

\section{LLM Statement}
\label{sec:llm}

We used GPT-6-Astra to help refine the manuscript's language and presentation, prepare its \LaTeX{} formatting and layout, and organize experimental results.
The authors retain full responsibility for verifying all model-assisted text, analyses, and references and for ensuring the accuracy and integrity of the final manuscript.

{
    \small
    \ifcsname r@supp:overview\endcsname
        \renewcommand*{\backrefxxx}[3]{\hyperlink{#3}{#1}}
    \fi
    \bibliographystyle{ieeenat_fullname}
    \bibliography{main}

@article{azzolini2025cosmos,
  title={{Cosmos-Reason1}: From physical common sense to embodied reasoning},
  author={Azzolini, Alisson and Bai, Junjie and Brandon, Hannah and Cao, Jiaxin and Chattopadhyay, Prithvijit and Chen, Huayu and Chu, Jinju and Cui, Yin and Diamond, Jenna and Ding, Yifan and others},
  journal={arXiv preprint arXiv:2503.15558},
  year={2025}
}

@article{bardes2024revisiting,
  title={Revisiting feature prediction for learning visual representations from video},
  author={Bardes, Adrien and Garrido, Quentin and Ponce, Jean and Chen, Xinlei and Rabbat, Michael and LeCun, Yann and Assran, Mahmoud and Ballas, Nicolas},
  journal={arXiv preprint arXiv:2404.08471},
  year={2024}
}

@inproceedings{bi2026motus,
  title={{Motus}: A unified latent action world model},
  author={Bi, Hongzhe and Tan, Hengkai and Xie, Shenghao and Wang, Zeyuan and Huang, Shuhe and Liu, Haitian and Zhao, Ruowen and Feng, Yao and Xiang, Chendong and Rong, Yinze and others},
  booktitle={Proceedings of the IEEE/CVF Conference on Computer Vision and Pattern Recognition},
  pages={35101--35113},
  year={2026}
}

@article{bjorck2025gr00t,
  title={{GR00T N1}: An open foundation model for generalist humanoid robots},
  author={Bjorck, Johan and Casta{\~n}eda, Fernando and Cherniadev, Nikita and Da, Xingye and Ding, Runyu and Fan, Linxi and Fang, Yu and Fox, Dieter and Hu, Fengyuan and Huang, Spencer and others},
  journal={arXiv preprint arXiv:2503.14734},
  year={2025}
}

@article{black2024pi_0,
  title={{$\pi_0$}: A Vision-Language-Action Flow Model for General Robot Control},
  author={Black, Kevin and Brown, Noah and Driess, Danny and Esmail, Adnan and Equi, Michael and Finn, Chelsea and Fusai, Niccolo and Groom, Lachy and Hausman, Karol and Ichter, Brian and others},
  journal={arXiv preprint arXiv:2410.24164},
  year={2024}
}

@article{brohan2023rt,
  title={{RT-2}: Vision-language-action models transfer web knowledge to robotic control},
  author={Brohan, Anthony and Brown, Noah and Carbajal, Justice and Chebotar, Yevgen and Chen, Xi and Choromanski, Krzysztof and Ding, Tianli and Driess, Danny and Dubey, Avinava and Finn, Chelsea and others},
  journal={arXiv preprint arXiv:2307.15818},
  year={2023}
}

@article{chen2026lawam,
  title={{LaWAM}: Latent world action models for efficient dynamics-aware robot policies},
  author={Chen, Jialei and Wang, Kai and Chen, Kang and Chen, Shuaihang and Gao, Feng and Tang, Wenhao and Li, Zhiyuan and Liu, Weilin and Yao, Zhuyu and Li, Boxun and others},
  journal={arXiv preprint arXiv:2606.15768},
  year={2026}
}

@article{chen2026abot,
  title={{ABot-M0.5}: Unified mobility-and-manipulation world action model},
  author={Chen, Ronghan and Yang, Yandan and Tang, Zuojin and Huo, Dongjie and Lin, Tong and Wu, Haoning and Liu, Haoyun and Chen, Yuzhi and Zheng, Lulu and Yuan, Botai and others},
  journal={arXiv preprint arXiv:2607.00678},
  year={2026}
}

@article{du2023learning,
  title={Learning universal policies via text-guided video generation},
  author={Du, Yilun and Yang, Sherry and Dai, Bo and Dai, Hanjun and Nachum, Ofir and Tenenbaum, Josh and Schuurmans, Dale and Abbeel, Pieter},
  journal={Advances in Neural Information Processing Systems},
  volume={36},
  pages={9156--9172},
  year={2023}
}

@inproceedings{fei2026libero,
  title={{LIBERO-Plus}: A progressive robustness benchmark for visual-language-action models},
  author={Fei, Senyu and Wang, Siyin and Shi, Junhao and Dai, Zihao and Cai, Jikun and Qian, Pengfang and Ji, Li and He, Xinzhe and Zhang, Shiduo and Fei, Zhaoye and others},
  booktitle={Proceedings of the IEEE/CVF Conference on Computer Vision and Pattern Recognition},
  pages={38574--38583},
  year={2026}
}

@article{gu2026right,
  title={The right future for action: Learning action-relevant predictive states in world action models},
  author={Gu, Qiwen and Li, Jifan and Gao, Bingjie and Chen, Rui and Tang, Jing and Chu, Xiangxiang and Zhao, Junqiao},
  journal={arXiv preprint arXiv:2609.23369},
  year={2026}
}

@article{huang2023voxposer,
  title={{VoxPoser}: Composable {3D} value maps for robotic manipulation with language models},
  author={Huang, Wenlong and Wang, Chen and Zhang, Ruohan and Li, Yunzhu and Wu, Jiajun and Fei-Fei, Li},
  journal={arXiv preprint arXiv:2307.05973},
  year={2023}
}

@article{huang2023simultaneous,
  title={Simultaneous image-to-zero and zero-to-noise: Diffusion models with analytical image attenuation},
  author={Huang, Yuhang and Qin, Zheng and Liu, Xinwang and Xu, Kai},
  journal={arXiv preprint arXiv:2306.13720},
  year={2023}
}

@article{huang2025ladi,
  title={{LaDi-WM}: A latent diffusion-based world model for predictive manipulation},
  author={Huang, Yuhang and Zhang, Jiazhao and Zou, Shilong and Liu, Xinwang and Hu, Ruizhen and Xu, Kai},
  journal={arXiv preprint arXiv:2505.11528},
  year={2025}
}

@article{huang2026paiworld,
  title={{PAIWorld}: A {3D}-Consistent World Foundation Model for Robotic Manipulation},
  author={Huang, Yuhang and Lv, Xuan and Xu, Junyan and Yu, Zhiyuan and Zhang, Jiazhao and Hu, Ruizhen and Feng, Wancheng and Zou, Shilong and Xiao, Hewen and Zhou, Ziqiao and others},
  journal={arXiv preprint arXiv:2606.18375},
  year={2026}
}

@article{kim2024openvla,
  title={{OpenVLA}: An open-source vision-language-action model},
  author={Kim, Moo Jin and Pertsch, Karl and Karamcheti, Siddharth and Xiao, Ted and Balakrishna, Ashwin and Nair, Suraj and Rafailov, Rafael and Foster, Ethan and Lam, Grace and Sanketi, Pannag and others},
  journal={arXiv preprint arXiv:2406.09246},
  year={2024}
}

@article{kim2025fine,
  title={Fine-tuning vision-language-action models: Optimizing speed and success},
  author={Kim, Moo Jin and Finn, Chelsea and Liang, Percy},
  journal={arXiv preprint arXiv:2502.19645},
  year={2025}
}

@article{kim2026cosmos,
  title={{Cosmos Policy}: Fine-tuning video models for visuomotor control and planning},
  author={Kim, Moo Jin and Gao, Yihuai and Lin, Tsung-Yi and Lin, Yen-Chen and Ge, Yunhao and Lam, Grace and Liang, Percy and Song, Shuran and Liu, Ming-Yu and Finn, Chelsea and others},
  journal={arXiv preprint arXiv:2601.16163},
  year={2026}
}

@inproceedings{ko2024learning,
  title={Learning to act from actionless videos through dense correspondences},
  author={Ko, Po-Chen and Mao, Jiayuan and Du, Yilun and Sun, Shao-Hua and Tenenbaum, Joshua B},
  booktitle={International Conference on Learning Representations},
  volume={2024},
  pages={40938--40958},
  year={2024}
}

@article{li2026causal,
  title={Causal world modeling for robot control},
  author={Li, Lin and Zhang, Qihang and Luo, Yiming and Yang, Shuai and Wang, Ruilin and Han, Fei and Yu, Mingrui and Gao, Zelin and Xue, Nan and Zhu, Xing and others},
  journal={arXiv preprint arXiv:2601.21998},
  year={2026}
}

@article{lin2025depth,
  title={{Depth Anything 3}: Recovering the visual space from any views},
  author={Lin, Haotong and Chen, Sili and Liew, Junhao and Chen, Donny Y and Li, Zhenyu and Shi, Guang and Feng, Jiashi and Kang, Bingyi},
  journal={arXiv preprint arXiv:2511.10647},
  year={2025}
}

@article{lin2026jepa,
  title={{JEPA-WAM}: Learning vision-language-action policies with joint-embedding world modeling},
  author={Lin, Yihan and He, Jiawei and Bao, Shifeng and Zhao, Chen and Li, Yang and Wang, Xiaobo and Wang, Yan and Chi, Cheng and Zhang, Jing},
  journal={arXiv preprint arXiv:2608.09381},
  year={2026}
}

@article{liu2023libero,
  title={{LIBERO}: Benchmarking knowledge transfer for lifelong robot learning},
  author={Liu, Bo and Zhu, Yifeng and Gao, Chongkai and Feng, Yihao and Liu, Qiang and Zhu, Yuke and Stone, Peter},
  journal={Advances in Neural Information Processing Systems},
  volume={36},
  pages={44776--44791},
  year={2023}
}

@article{gonzalez2026spatially,
  title={Spatially aware world action model via geometric latent diffusion},
  author={{Lopetegui Gonzalez}, Javier Alejandro and Pacaud, Paul and Schmid, Cordelia},
  journal={arXiv preprint arXiv:2609.02531},
  year={2026}
}

@article{luo2026being,
  title={{Being-H0.7}: A latent world-action model from egocentric videos},
  author={Luo, Hao and Zhang, Wanpeng and Feng, Yicheng and Zheng, Sipeng and Xu, Haiweng and Xu, Chaoyi and Xi, Ziheng and Fu, Yuhui and Lu, Zongqing},
  journal={arXiv preprint arXiv:2605.00078},
  year={2026}
}

@article{luo2026rovla,
  title={{RoVLA}: Multi-Consistency Constraints for Robust Vision-Language-Action Models},
  author={Luo, Jingzhou and Wen, Yifan and Bai, Yongjie and Song, Xinshuai and Liu, Yang and Lin, Liang},
  journal={arXiv preprint arXiv:2605.19678},
  year={2026}
}

@article{lv2025f1,
  title={{F1}: A vision-language-action model bridging understanding and generation to actions},
  author={Lv, Qi and Kong, Weijie and Li, Hao and Zeng, Jia and Qiu, Zherui and Qu, Delin and Song, Haoming and Chen, Qizhi and Deng, Xiang and Pang, Jiangmiao},
  journal={arXiv preprint arXiv:2509.06951},
  year={2025}
}

@article{lyu2026lda,
  title={{LDA-1B}: Scaling latent dynamics action model via universal embodied data ingestion},
  author={Lyu, Jiangran and Liu, Kai and Zhang, Xuheng and Liao, Haoran and Feng, Yusen and Zhu, Wenxuan and Shen, Tingrui and Chen, Jiayi and Zhang, Jiazhao and Dong, Yifei and others},
  journal={arXiv preprint arXiv:2602.12215},
  year={2026}
}

@article{nasiriany2411rt,
  title={{RT-Affordance}: Affordances are versatile intermediate representations for robot manipulation},
  author={Nasiriany, Soroush and Kirmani, Sean and Ding, Tianli and Smith, Laura and Zhu, Yuke and Driess, Danny and Sadigh, Dorsa and Xiao, Ted},
  journal={arXiv preprint arXiv:2411.02704},
  year={2024}
}

@article{team2024octo,
  title={{Octo}: An open-source generalist robot policy},
  author={{Octo Model Team} and Ghosh, Dibya and Walke, Homer and Pertsch, Karl and Black, Kevin and Mees, Oier and Dasari, Sudeep and Hejna, Joey and Kreiman, Tobias and Xu, Charles and others},
  journal={arXiv preprint arXiv:2405.12213},
  year={2024}
}

@article{oquab2023dinov2,
  title={{DINOv2}: Learning robust visual features without supervision},
  author={Oquab, Maxime and Darcet, Timoth{\'e}e and Moutakanni, Th{\'e}o and Vo, Huy and Szafraniec, Marc and Khalidov, Vasil and Fernandez, Pierre and Haziza, Daniel and Massa, Francisco and El-Nouby, Alaaeldin and others},
  journal={arXiv preprint arXiv:2304.07193},
  year={2023}
}

@article{intelligence2025pi_,
  title={{$\pi_{0.5}$}: a Vision-Language-Action Model with Open-World Generalization},
  author={{Physical Intelligence} and Black, Kevin and Brown, Noah and Darpinian, James and Dhabalia, Karan and Driess, Danny and Esmail, Adnan and Equi, Michael and Finn, Chelsea and Fusai, Niccolo and others},
  journal={arXiv preprint arXiv:2504.16054},
  year={2025}
}

@inproceedings{shridhar2023perceiver,
  title={{Perceiver-Actor}: A multi-task transformer for robotic manipulation},
  author={Shridhar, Mohit and Manuelli, Lucas and Fox, Dieter},
  booktitle={Conference on Robot Learning},
  pages={785--799},
  year={2023},
  organization={PMLR}
}

@article{simeoni2025dinov3,
  title={{DINOv3}},
  author={Sim{\'e}oni, Oriane and Vo, Huy V and Seitzer, Maximilian and Baldassarre, Federico and Oquab, Maxime and Jose, Cijo and Khalidov, Vasil and Szafraniec, Marc and Yi, Seungeun and Ramamonjisoa, Micha{\"e}l and others},
  journal={arXiv preprint arXiv:2508.10104},
  year={2025}
}

@article{community2026starvla,
  title={{StarVLA}: A {Lego}-like Codebase for Vision-Language-Action Model Developing},
  author={{StarVLA Community}},
  journal={arXiv preprint arXiv:2604.05014},
  year={2026}
}

@inproceedings{sun2026vla,
  title={{VLA-JEPA}: Enhancing vision-language-action model with latent world model},
  author={Sun, Jingwen and Zhang, Wenyao and Qi, Zekun and Ren, Shaojie and Liu, Zezhi and Zhu, Hanxin and Sun, Guangzhong and Jin, Xin and Chen, Zhibo},
  booktitle={European Conference on Computer Vision},
  pages={478--497},
  year={2026},
  organization={Springer}
}

@inproceedings{tian2025predictive,
  title={Predictive inverse dynamics models are scalable learners for robotic manipulation},
  author={Tian, Yang and Yang, Sizhe and Zeng, Jia and Wang, Ping and Lin, Dahua and Dong, Hao and Pang, Jiangmiao},
  booktitle={International Conference on Learning Representations},
  volume={2025},
  pages={92033--92052},
  year={2025}
}

@inproceedings{wang2026vla,
  title={{VLA-Adapter}: An effective paradigm for tiny-scale vision-language-action model},
  author={Wang, Yihao and Ding, Pengxiang and Li, Lingxiao and Cui, Can and Ge, Zirui and Tong, Xinyang and Song, Wenxuan and Zhao, Han and Zhao, Wei and Hou, Pengxu and others},
  booktitle={Proceedings of the AAAI Conference on Artificial Intelligence},
  volume={40},
  number={22},
  pages={18638--18646},
  year={2026}
}

@article{wang2026openwam,
  title={{OpenWAM}: An open, modular exploration towards systematic world-action model pretraining},
  author={Wang, Yuran and Huang, Siqiao and Li, Mingleyang and Zhang, Chenhao and Liang, Jiaqi and Jin, Weiyang and Chen, Yue and Chi, Xuemin and Zhou, Donghao and Yu, Qize and others},
  journal={arXiv preprint arXiv:2609.07398},
  year={2026}
}

@article{wen2023any,
  title={Any-point trajectory modeling for policy learning},
  author={Wen, Chuan and Lin, Xingyu and So, John and Chen, Kai and Dou, Qi and Gao, Yang and Abbeel, Pieter},
  journal={arXiv preprint arXiv:2401.00025},
  year={2023}
}

@inproceedings{wu2024unleashing,
  title={Unleashing large-scale video generative pre-training for visual robot manipulation},
  author={Wu, Hongtao and Jing, Ya and Cheang, Chilam and Chen, Guangzeng and Xu, Jiafeng and Li, Xinghang and Liu, Minghuan and Li, Hang and Kong, Tao},
  booktitle={International Conference on Learning Representations},
  volume={2024},
  pages={10641--10662},
  year={2024}
}

@article{yang2026lila,
  title={{LiLa-WAM}: Lightweight latent reasoning world-action model for robotic manipulation},
  author={Yang, Fan and Su, Yuting and Wang, Xiaobo and You, Yuncheng and Fan, Fugui and Wu, Yuting and Wu, Minghui and Zhao, Chenxu and Ning, JiaHong and Jing, Peiguang},
  journal={arXiv preprint arXiv:2608.03701},
  year={2026}
}

@article{yang2026abot,
  title={{ABot-M0}: {VLA} foundation model for robotic manipulation with action manifold learning},
  author={Yang, Yandan and Zeng, Shuang and Lin, Tong and Chang, Xinyuan and Qi, Dekang and Xiao, Junjin and Liu, Haoyun and Chen, Ronghan and Chen, Yuzhi and Huo, Dongjie and others},
  journal={arXiv preprint arXiv:2602.11236},
  year={2026}
}

@article{ye2026world,
  title={World action models are zero-shot policies},
  author={Ye, Seonghyeon and Ge, Yunhao and Zheng, Kaiyuan and Gao, Shenyuan and Yu, Sihyun and Kurian, George and Indupuru, Suneel and Tan, You Liang and Zhu, Chuning and Xiang, Jiannan and others},
  journal={arXiv preprint arXiv:2602.15922},
  year={2026}
}

@article{yuan2026fast,
  title={{Fast-WAM}: Do world action models need test-time future imagination?},
  author={Yuan, Tianyuan and Dong, Zibin and Liu, Yicheng and Zhao, Hang},
  journal={arXiv preprint arXiv:2603.16666},
  year={2026}
}

@article{zhang2026imagewam,
  title={{ImageWAM}: Do World Action Models Really Need Video Generation, or Just Image Editing?},
  author={Zhang, Yuyang and Zhang, Wenyao and Qi, Zekun and Zhang, He and Lin, Haitao and Zhang, Jingbo and Mu, Yao and Yang, Xiaokang and Zeng, Wenjun and Jin, Xin},
  journal={arXiv preprint arXiv:2606.19531},
  year={2026}
}

@article{zhao2026faster,
  title={{Faster-WAM}: Efficient inference-time future conditioning for robust world action models},
  author={Zhao, Weiheng and Jiang, Haoyi and Shi, Xin and Liu, Liu and Huang, Fan and Su, Zhizhong and Sui, Wei and Wang, Xinggang},
  journal={arXiv preprint arXiv:2608.04404},
  year={2026}
}

@article{zheng2026pokevla,
  title={{PokeVLA}: Empowering Pocket-Sized Vision-Language-Action Model with Comprehensive World Knowledge Guidance},
  author={Zheng, Yupeng and Li, Xiang and Gu, Songen and Zheng, Yuhang and Tian, Shuai and Li, Weize and Wang, Linbo and Fei, Senyu and Li, Pengfei and Gao, Yinfeng and others},
  journal={arXiv preprint arXiv:2604.20834},
  year={2026}
}

@inproceedings{zhong2026acot,
  title={{ACoT-VLA}: Action chain-of-thought for vision-language-action models},
  author={Zhong, Linqing and Liu, Yi and Wei, Yifei and Xiong, Ziyu and Liu, Si and Ren, Guanghui},
  booktitle={Proceedings of the IEEE/CVF Conference on Computer Vision and Pattern Recognition},
  pages={8152--8162},
  year={2026}
}

@article{zhong2026noise,
  title={From Noise to Intent: Anchoring Generative {VLA} Policies with Residual Bridges},
  author={Zhong, Yiming and He, Yaoyu and Yang, Zemin and Tian, Pengfei and Huang, Yifan and Huang, Qingqiu and Zhu, Xinge and Ma, Yuexin},
  journal={arXiv preprint arXiv:2604.21391},
  year={2026}
}

@article{zhu2023learning,
  title={Learning generalizable manipulation policies with object-centric {3D} representations},
  author={Zhu, Yifeng and Jiang, Zhenyu and Stone, Peter and Zhu, Yuke},
  journal={arXiv preprint arXiv:2310.14386},
  year={2023}
}
}

\makeatletter
\@for\suppcounter:=section,figure,table,equation\do{%
  \immediate\write\@auxout{\string\newlabel{main-end-\suppcounter}{{\arabic{\suppcounter}}{}{}{}{}}}}
\makeatother

\clearpage
\setcounter{page}{1}
\maketitlesupplementary

\makeatletter
\setlength{\@fptop}{0pt}
\setlength{\@dblfptop}{0pt}
\setlength{\@dblfpsep}{10pt}
\makeatother
\setcounter{topnumber}{1}
\captionsetup[table]{justification=justified,singlelinecheck=false}

\label{supp:overview}

In this supplementary material, we first describe the architecture of \ours{} in Sec.~\ref{supp:arch} and outline the training recipe and inference procedure in Sec.~\ref{supp:training}.
We then present additional quantitative results in Sec.~\ref{supp:quant} and qualitative results in Sec.~\ref{supp:qual}, followed by details of our real-robot deployment in Sec.~\ref{supp:real}.

\section{Architecture}
\label{supp:arch}

\subsection{Visual and Instruction Tokenization}
\label{supp:arch-encoders}

\para{Visual encoders.}
We extract object-centric features with DINOv3 ViT-B/16~\cite{simeoni2025dinov3} and geometric features with the DA3-BASE checkpoint of Depth Anything 3~\cite{lin2025depth}. Both encoders are frozen.
In the single-arm LIBERO setup, both encoders process $224\times224$ RGB images from a third-person camera and a wrist-mounted camera.
For each view, the final layer of DINOv3 yields a $14\times14$ grid of $768$-dimensional patch tokens, while DA3 yields a $16\times16$ grid of $1536$-dimensional patch tokens.

\para{Instruction tokenization.}
We tokenize each task instruction with the Cosmos-Reason1-7B tokenizer~\cite{azzolini2025cosmos}, padding or truncating the sequence to 64 tokens.
For each token, we concatenate the normalized hidden states from all layers of the frozen language encoder. We cache the resulting instruction embeddings and reuse them across replanning steps.
The parameter counts in \cref{tab:libero,tab:libero-plus} cover the policy and its two visual encoders.

\subsection{Task-Aware Spatiotemporal Compression}
\label{supp:arch-tasc}

As shown in Fig.~\ref{fig:pipeline}(b) of the main paper, TASC first compresses the patch grid of each camera view, then lets the current tokens attend to earlier observations. The DINOv3 and DA3 streams use the same architecture with separate parameters. For \oursB{} on two-camera LIBERO, TASC compresses 2,712 patch tokens across three frames into 128 visual context tokens, with 64 per stream, as listed in \cref{tab:supp-token-budget}.

\begin{table}[t]
  \centering
  \caption{\textbf{Visual token counts before and after TASC.}}
  \label{tab:supp-token-budget}
  \footnotesize
  \renewcommand{\arraystretch}{0.95}
  \setlength{\tabcolsep}{3pt}

  \begin{tabularx}{\columnwidth}{@{}l*{2}{>{\centering\arraybackslash}X}@{}}
    \toprule
     & DINOv3 & DA3 \\
    \midrule
    Patch grid per view & $14\times14$ & $16\times16$ \\
    Channels $d^m$ & 768 & 1536 \\
    Patches per frame ($V{=}2$) & 392 & 512 \\
    Frames ($|\mathcal H|$) & 3 & 3 \\
    Input patches & 1176 & 1536 \\
    \midrule
    Scene-context tokens $K_c$ per view & 16 ($4\times4$) & 16 ($4\times4$) \\
    Task-aware tokens $K_r$ per view & 16 & 16 \\
    Compressed tokens (after fusion) & 64 & 64 \\
    Token channels $d$ & 256 & 256 \\
    \midrule
    Total input / compressed & \multicolumn{2}{c}{$2{,}712\rightarrow128$ ($21.2\times$)} \\
    \bottomrule
  \end{tabularx}
\end{table}

\begin{figure*}[!t]
  \centering
  \includegraphics[width=\textwidth]{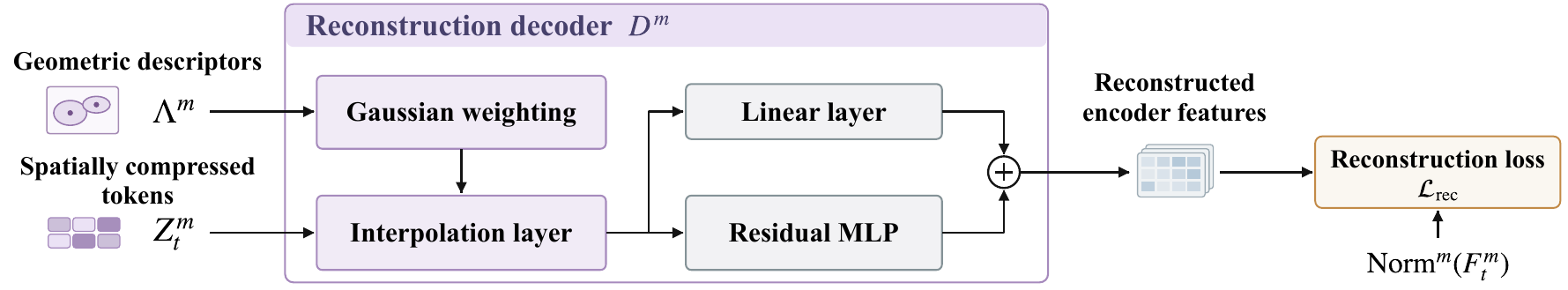}
  \caption{\textbf{Reconstruction decoder.}
  The decoder $D^m$ takes the spatially compressed tokens $Z_t^m$ and their geometric descriptors $\Lambda^m$ and reconstructs the normalized encoder feature at each patch location.}
  \label{fig:supp-tasc}
\end{figure*}

\para{Spatial compression.}
For each camera view, we normalize the encoder features and project each patch to a value that can be pooled.
One branch averages these values within each cell of a fixed $4\times4$ grid, preserving a coarse representation of the entire view.
A second branch selects patches according to the task. We combine the instruction embedding with the available robot state to condition 16 learned queries. Each query scores the current patch keys, which encode visual content, patch position, and camera identity.
We add a learned spatial prior to the scores before applying a softmax over patches, as defined in \cref{eq:task_routing} in the main paper. Each prior is initialized around a different grid cell, giving the queries distinct starting regions.

Stacking the 16 grid-pooling maps and the 16 task-aware maps gives the pooling matrix $W_t^m$ for this view and stream $m$.
We compute $W_t^m$ from the current observation and apply it to the patch values at $t$, $t-8$, and $t-16$. Thus, each of the 32 tokens summarizes the same image locations in all three frames. Changes in its value reflect changes in the observed features at those locations.

\para{Temporal fusion.}
We concatenate the spatial tokens from both cameras within each frame. The current tokens form the queries. To build the memory, we add a learned embedding for offset $-8$ or $-16$ to each past token and collect the tokens from both offsets and both views. The embeddings identify how far back each observation was taken.

Each current token attends over the available memory, using past tokens as keys and values. It can draw information from either camera and either past frame, including locations outside its own pooling region. We mask missing frames before the attention weights are normalized. A learned gate scales the retrieved information before we add it to the current token, as in \cref{eq:history_fusion} of the main paper.
This leaves one fused token per current token. At the start of an episode, when neither past observation is available, the visual expert receives the current tokens directly.

\para{Projection.}
Each spatial token's pooling weights define a center $\mu_k$ and a variance $v_k$ along each image axis. An MLP takes these four values and an indicator of whether the token came from grid or task-aware pooling. The visual expert embeds the fused tokens $\widetilde Z_t^m$ and adds the corresponding layout embeddings. The noisy future residual at the same token position receives the same layout embedding.

\para{Reconstruction decoder.}
The interpolation layer in \cref{fig:supp-tasc} computes a feature $u_j$ at each patch location $x_j$. Its Gaussian weights depend on the center $\mu_{k,a}$ and variance $v_{k,a}$ of token $k$ along each image axis $a$.
\begin{equation}
\begin{aligned}
  \alpha_{jk}&=\operatorname{softmax}_k\!\Big(-\tfrac12\sum_{a}\frac{(x_{j,a}-\mu_{k,a})^2}{\max(v_{k,a},\,0.04)}\Big),\\
  u_j&=\textstyle\sum_k\alpha_{jk}(Z_t^m)_k .
\end{aligned}
\label{eq:supp-decoder}
\end{equation}
A linear layer maps $u_j$ to the encoder feature space, and a residual MLP adds a correction. During training, frames $t$ and $t+H$ share the pooling weights computed at $t$. We reconstruct each frame from its own tokens and average the patchwise squared error across both frames and visual streams, following \cref{eq:feature_reconstruction} of the main paper.

\subsection{Event-Region Supervision}
\label{supp:arch-event}

We construct the masks for the event loss in Eq.~\ref{eq:event_supervision} of the main paper from the demonstration gripper commands and end-effector positions.
A transition to a close or open command defines a closing or opening event, respectively, if the new command persists for at least three control steps.
At each training step $t$, we look for the next closing event and the next opening event within the following 64 control steps.
For each valid event, we project the end-effector position at the event time into each $224\times224$ camera view at time $t$. The region mask $M_e^m$ marks every patch that intersects a disk of radius 21 pixels centered on the projected point. This disk can cover nearby objects or occluded surfaces.
We apply the same translation, scaling, and rotation to the image and its mask.
We assign two of the first four task-aware tokens to the next closing event and two to the next opening event. The remaining 12 receive supervision through the other training losses.
Events outside the look-ahead window or projected outside the image are masked, and the loss is averaged over the valid events and views of each sample.

\subsection{Mixture-of-Transformers}
\label{supp:arch-mot}

\para{Three-expert architecture.}
In Fig.~\ref{fig:pipeline}(c) of the main paper, the object-centric and geometric experts each take 64 clean context tokens from TASC together with the noisy future residual tokens of their own stream. The action expert takes a state token followed by the 16 noisy actions. The state token encodes end-effector position, orientation, and gripper state in a two-arm layout with inactive coordinates masked. An embodiment embedding identifies the robot.
After the final block, the two visual heads predict their respective future residual denoising targets. The action expert predicts the action denoising target and its sampled noise.

Within each block, each expert projects its tokens to queries, keys, and values for one masked joint attention operation. Each expert then projects its attention output back to its own width and applies its own feed-forward network. Before that network, the two visual experts also attend to the instruction tokens. All three experts receive the pooled instruction and the noise-level embedding through adaptive layer normalization. We fix the noise level at zero for clean visual context tokens, so their keys and values can be reused across denoising steps.

\para{Attention mask.}
\Cref{tab:supp-mask} groups together the object-centric and geometric token types that have identical visibility in Fig.~\ref{fig:pipeline}(c) of the main paper. Context queries read both visual contexts. Future-residual queries read both contexts and both sets of future residuals. State and action queries read both contexts and the entire state-action sequence. This lets the action expert reuse cached visual keys and values across denoising steps.
\begin{table}[t]
  \centering
  \caption{\textbf{Attention in one MoT layer.} A check marks a visible key/value group. Context and future each contain 64 tokens from each visual stream. The action group contains the state and the entire noisy action chunk.}
  \label{tab:supp-mask}
  \footnotesize

  \begin{tabular*}{\columnwidth}{@{\extracolsep{\fill}}lccc@{}}
    \toprule
    Query $\backslash$ key & Context (128) & Future (128) & Action (17) \\
    \midrule
    Context & $\checkmark$ & & \\
    Future residual & $\checkmark$ & $\checkmark$ & \\
    State and action & $\checkmark$ & & $\checkmark$ \\
    \bottomrule
  \end{tabular*}
\end{table}

\para{Model sizes.}
\oursS{}, \oursB{}, and \oursL{} have approximately 0.3B, 0.5B, and 1.0B parameters, respectively. The two frozen visual backbones contribute 172.3M parameters to each total, with 85.7M from DINOv3 and 86.6M from DA3. The remaining 128.3M, 299.4M, and 835.5M parameters, respectively, belong to the trainable policy, including TASC, the three experts, and their prediction heads. We exclude the frozen Cosmos-Reason1-7B instruction encoder from all three totals and cache its embeddings across replanning steps.

We scale the policy by changing the number of MoT blocks, attention heads, and hidden widths while keeping the three-expert structure, attention mask, and visual token count fixed. All three sizes normalize queries and keys and use a feed-forward expansion factor of four. \Cref{tab:supp-model-sizes} gives the depth, widths, and parameter counts for each model.
\begin{table}[t]
  \centering
  \caption{\textbf{MoT configurations and parameter counts.}
   Totals include the trainable policy and both frozen visual backbones. }
  \label{tab:supp-model-sizes}
  \footnotesize
  \renewcommand{\arraystretch}{0.95}
  \setlength{\tabcolsep}{3pt}

  \begin{tabularx}{\columnwidth}{@{}l*{3}{>{\centering\arraybackslash}X}@{}}
    \toprule
     & \oursS{} & \oursB{} & \oursL{} \\
    \midrule
    Layers & 11 & 12 & 21 \\
    Attention heads & 8 & 12 & 16 \\
    Visual expert width & 512 & 768 & 1024 \\
    Action expert width & 256 & 384 & 512 \\
    Condition width & 160 & 256 & 256 \\
    Frozen visual params & 172.3M & 172.3M & 172.3M \\
    Trainable params & 128.3M & 299.4M & 835.5M \\
    Total params & 0.30B & 0.47B & 1.01B \\
    Latency (ms) & 15.5 & 16.5 & 22.7 \\
    \bottomrule
  \end{tabularx}
\end{table}

\section{Training Details and Inference Procedure}
\label{supp:training}

\subsection{Training Details}
\label{supp:training-recipe}

\para{Optimization.}
All demonstrations used to train the simulation policy come from LIBERO~\cite{liu2023libero}. For each of its 40 tasks, we split the demonstrations by trajectory with seed 0, using 48 for training and two for validation. We freeze the visual and instruction encoders and jointly train TASC, its reconstruction decoders, and the MoT. The three model sizes share the optimizer settings and loss weights in \cref{tab:supp-training}.

\begin{table}[t]
  \centering
  \caption{\textbf{Training hyper-parameters on LIBERO.}}
  \label{tab:supp-training}
  \footnotesize
  \renewcommand{\arraystretch}{0.95}
  \setlength{\tabcolsep}{3pt}

  \begin{tabularx}{\columnwidth}{@{}>{\raggedright\arraybackslash}X l@{}}
    \toprule
    Optimizer & AdamW, weight decay 0.01 \\
    Learning rate & $10^{-4}$, cosine decay to $10^{-6}$ \\
    Warm-up & 5\% of the updates \\
    Updates & 51{,}900 \\
    Global batch size & 512 (64 per GPU $\times$ 8 H200) \\
    Precision & bf16 mixed precision \\
    Gradient clipping & 1.0 \\
    Random seed & 0 \\
    \midrule
    Cameras / resolution & agent view + wrist, $224\times224$ \\
    History offsets $\mathcal H$ & $\{-16,-8,0\}$ \\
    Action horizon $H$ & 16 steps (future target at $t+16$) \\
    Action space & 7-D cumulative OSC chunk, per-lag scaling \\
    Noise level $\tau$ & $\mathcal U[0.001,1]$, shared across targets \\
    Loss weights $\lambda_1,\lambda_2,\lambda_3$ & 0.1, 0.1, 0.02 \\
    \midrule
    Frozen modules & DINOv3, DA3, Cosmos-Reason-1 \\
    Sampling steps at inference & 1 \\
    \bottomrule
  \end{tabularx}
\end{table}

\para{Action targets and normalization.}
We encode the next $H=16$ demonstrated LIBERO commands relative to the start of the chunk. At step $h$, we sum the first $h$ commanded translations, compose the corresponding rotations in execution order, and express the rotation as an axis-angle vector. For each of these six coordinates and each $h$, we divide by the 99th percentile of its absolute values in the training split, excluding padded steps, and clip to $[-1,1]$. The seventh coordinate is the gripper command at step $h$, on its original scale. We denote the resulting clean chunk by $A_t$.

\para{Action denoising.}
For each example, we sample one noise level $\tau\sim\mathcal U[0.001,1]$ for the action chunk and both future visual residuals, with independent Gaussian noise for each target. For the actions, the noisy input is $a_\tau=(1-\tau)A_t+\tau\epsilon^{\mathrm a}$, where $\epsilon^{\mathrm a}\sim\mathcal N(0,I)$. Given the state token, the noisy action tokens, and the visual context, the action expert predicts $\widehat c^{\mathrm a}$ and $\widehat\epsilon^{\mathrm a}$ for the entire chunk. We sum the two mean squared errors against $-A_t$ and $\epsilon^{\mathrm a}$, respectively, over valid action entries (\cref{eq:action_loss} in the main paper).

\subsection{Inference Procedure}
\label{supp:arch-inference}

At each replan, TASC fuses the current and available past observations into 128 visual context tokens. Because these tokens attend only to one another in joint attention, the visual experts can compute their layer-wise keys and values $\mathcal C_t$ once per replan. Starting from Gaussian noise, the action expert denoises the entire chunk in $S$ steps using the state, instruction, and cached context. Future visual residuals are needed only during training.

The sum of the two action predictions estimates $\epsilon^{\mathrm a}-A_t$, the slope of the training interpolation. Algorithm~\ref{alg:supp-inference} uses this slope to estimate the clean chunk at each step and update it to the next noise level. After denormalization, we recover per-step commands from successive differences in translation and relative rotations, and threshold each gripper command at zero. On LIBERO we execute the first $R=8$ of the $H=16$ commands before replanning.

\begin{algorithm}[H]
\caption{Inference procedure of \ours{}.}
\label{alg:supp-inference}
\footnotesize

\begin{minipage}{\linewidth}\normalfont
\begin{algorithmic}[1]
\Require Current images $I_t$, robot state $s_t$, cached instruction $e_\ell$, and available history features at $t-16$ and $t-8$
\State $F_t \gets \Call{EncodeViews}{I_t}$ \Comment{DINOv3 and DA3}
\State $\widetilde Z_t \gets \Call{TASC}{F_t,F_{t-16},F_{t-8},s_t,e_\ell}$
\State $\mathcal C_t \gets \Call{VisualKV}{\widetilde Z_t,e_\ell}$ \Comment{all MoT layers}
\State Sample normalized action noise $a\sim\mathcal N(0,I)$ for $H$ steps
\For{$j=0,\ldots,S-1$}
  \State $\tau \gets 1-j/S$, \quad $\tau' \gets 1-(j+1)/S$
  \State $(\hat c,\hat\epsilon)\gets\Call{ActionExpert}{a,\tau,s_t,e_\ell,\mathcal C_t}$
  \State $v\gets\hat c+\hat\epsilon$
  \State $\hat a_0\gets\operatorname{clip}_{[-1,1]}(a-\tau v)$
  \State $a\gets\hat a_0+\tau'v$
\EndFor
\State $A_{1:H}\gets\Call{Denormalize}{a}$
\State $u_{1:H}\gets\Call{DecodeCommands}{A_{1:H}}$
\State Execute $u_1,\ldots,u_R$, then replan with a new observation.
\end{algorithmic}
\end{minipage}
\end{algorithm}

\subsection{Inference Latency}
\label{supp:quant-latency}

With one denoising step, compiled \oursS{}, \oursB{} and \oursL{} take 15.5, 16.5 and 22.7\,ms per action chunk, respectively. For \oursB{}, this corresponds to about 60 chunks per second. \Cref{tab:supp-latency} compares eager and compiled execution at one and ten steps. We report mean latency after warm-up on one RTX 4090\,D at batch size one, from images and robot state in CPU memory to actions in CPU memory. Model weights are in FP32, and instruction embeddings are cached. The timings exclude model loading, compilation, simulation and rendering. In the compiled \oursB{} profile in \cref{tab:supp-latency-breakdown}, the two frozen visual encoders take 8.2\,ms and the policy takes 7.3\,ms. The shared encoders account for about half the total, which limits the speedup from reducing policy size.

\begin{table}[t]
  \centering
  \caption{\textbf{Inference latency per action chunk} (ms) with $S=1$ and $S=10$ denoising steps. The $S=10$ columns come from a separate run with the same protocol.}
  \label{tab:supp-latency}
  \footnotesize
  \begin{tabularx}{\columnwidth}{@{}Xrrrr@{}}
    \toprule
     & \multicolumn{2}{c}{$S=1$} & \multicolumn{2}{c}{$S=10$} \\
    \cmidrule(lr){2-3}\cmidrule(l){4-5}
    Model & Eager & Compiled & Eager & Compiled \\
    \midrule
    \oursS{} & 28.2 & 15.5 & 53.9 & 23.7 \\
    \oursB{} & 29.0 & 16.5 & 56.2 & 25.2 \\
    \oursL{} & 39.3 & 22.7 & 84.7 & 42.2 \\
    \bottomrule
  \end{tabularx}
\end{table}

\begin{table}[t]
  \centering
  \caption{\textbf{Latency breakdown of \oursB{}} (ms, $S=1$). Each stage is timed with CUDA synchronization around it, which adds a small overhead, so the total is slightly above the end-to-end latency in \cref{tab:supp-latency}. The three policy sub-rows are timed with each part compiled separately.}
  \label{tab:supp-latency-breakdown}
  \footnotesize
  \begin{tabularx}{\columnwidth}{@{}Xrr@{}}
    \toprule
    Stage & Eager & Compiled \\
    \midrule
    Image preprocessing and upload & 0.2 & 0.2 \\
    DINOv3 encoder (2 views) & 4.4 & 3.7 \\
    DA3 encoder (2 views) & 7.2 & 4.5 \\
    Policy & 17.5 & 7.3 \\
    \quad Conditioning and TASC & 2.3 & 2.0 \\
    \quad Visual experts, keys and values & 11.9 & 3.7 \\
    \quad Action expert, one step & 3.1 & 1.3 \\
    State encoding, action decoding, copy & 1.1 & 1.1 \\
    \midrule
    Total & 30.3 & 16.7 \\
    \bottomrule
  \end{tabularx}
\end{table}

\para{Compact visual context.}
The two encoders produce 904 patch tokens per frame from the two views, or 2{,}712 tokens for the three frames in the history. TASC compresses them into 128 visual context tokens, so the MoT visual experts process a short sequence. Computing their keys and values for all layers takes 3.7\,ms. With one denoising step in eager mode, \oursB{} takes 29.0\,ms per chunk in \cref{tab:supp-latency}. In a separate timing run, the variant without compression processes all patch tokens and takes 60.3\,ms per chunk.

\para{One-step action generation.}
With $S=1$, the action expert takes the chunk directly from noise level 1 to 0. Compiled \oursB{} takes 16.5\,ms per chunk with one denoising step and 25.2\,ms with ten.

\para{Feature caching.}
We cache the encoder features of each observation for use as history, so each replanning step encodes only the two current images. Under the mask in \cref{tab:supp-mask}, visual context queries attend only to visual context. We therefore compute their keys and values once per replan. Each denoising step reuses this cache and runs the action expert on one state token and 16 action tokens. A single compiled action step takes 1.3\,ms.

\para{Compilation.}
We compile both encoders and the policy with \texttt{torch.compile} using the Inductor backend. At batch size one, Inductor can fuse short operations such as normalization and gating. The visual-expert stage takes 3.7\,ms after compilation, down from 11.9\,ms in eager mode. The fixed visual token count, image size and action horizon keep input shapes constant throughout the timing run.

\section{More Quantitative Results}
\label{supp:quant}

\subsection{Additional Model Ablations}
\label{supp:additional-ablations}

\begin{table}[t]
  \centering
  \caption{\textbf{Additional ablations of \oursB{} on LIBERO-Plus.} }
  \label{tab:supp-additional-ablations}
  \footnotesize
  \setlength{\tabcolsep}{2pt}
  \begin{tabularx}{\columnwidth}{@{}>{\raggedright\arraybackslash}Xrrrr@{}}
    \toprule
    Perturbation & \shortstack[r]{Full\\model}
      & \shortstack[r]{w/o TASC\\instruction}
      & \shortstack[r]{w/o TASC instr. \\$\&$ event loss}
      & \shortstack[r]{w/o\\world loss} \\
    \midrule
    Camera viewpoints     & 97.87 & 92.93 & 90.56 & 92.56 \\
    Robot initial states  & 61.87 & 52.26 & 50.84 & 53.94 \\
    Language instructions & 96.49 & 92.97 & 92.45 & 93.30 \\
    Light conditions      & 96.32 & 92.82 & 95.27 & 93.52 \\
    Background textures   & 82.25 & 77.97 & 73.70 & 76.77 \\
    Sensor noise          & 98.50 & 93.82 & 94.57 & 96.81 \\
    Object layouts        & 78.62 & 76.26 & 76.00 & 74.89 \\
    \midrule
    Overall               & \textbf{87.42} & 82.64 & 81.86 & 83.11 \\
    \bottomrule
  \end{tabularx}
\end{table}

\para{Instruction and event supervision.}
With no instruction input to TASC, removing the event loss lowers success most on background textures, from 77.97\% to 73.70\% in \cref{tab:supp-additional-ablations}. Background changes account for 46 of the 78 net fewer successes, suggesting that gripper-event supervision helps the compressor handle changes in appearance.

\para{Future feature prediction.}
The full model succeeds on 87.42\% of trials, compared with 83.11\% without the two future feature losses. These gains suggest that manipulation benefits from modeling task-aware scene dynamics and temporal structure.

\subsection{Visual Token Budget}
\label{supp:visual-token-budget}

\begin{table}[t]
  \centering
  \caption{\textbf{Visual token budget on LIBERO-Plus.}}
  \label{tab:supp-token-budget-ablation}
  \footnotesize
  \setlength{\tabcolsep}{4pt}
  \begin{tabularx}{\columnwidth}{@{}Xrrr@{}}
    \toprule
    Visual context tokens & 64 & 128 & 256 \\
    \midrule
    Camera viewpoints    & 96.81 & 97.87 & 96.50 \\
    Robot initial states & 60.26 & 61.87 & 57.87 \\
    Language instructions & 94.93 & 96.49 & 96.29 \\
    Light conditions     & 95.97 & 96.32 & 97.29 \\
    Background textures  & 80.48 & 82.25 & 84.94 \\
    Sensor noise         & 97.25 & 98.50 & 97.88 \\
    Object layouts       & 77.51 & 78.62 & 79.41 \\
    \midrule
    Overall              & 86.16 & \textbf{87.42} & 86.97 \\
    \bottomrule
  \end{tabularx}
\end{table}

Increasing the budget from 64 to 128 tokens improves all seven categories in \cref{tab:supp-token-budget-ablation} and raises overall success from 86.16\% to 87.42\%. Most of the gain comes from multi-stage tasks in the Long suite, which account for 108 of the 126 net additional successes.

At 256 tokens, success improves further under lighting, background and layout changes, but falls from 61.87\% to 57.87\% under changes to the robot's initial state. Overall success drops slightly to 86.97\%, despite the twofold increase in visual tokens.

\begin{figure*}[!t]
  \centering
  \includegraphics[width=0.94\textwidth]{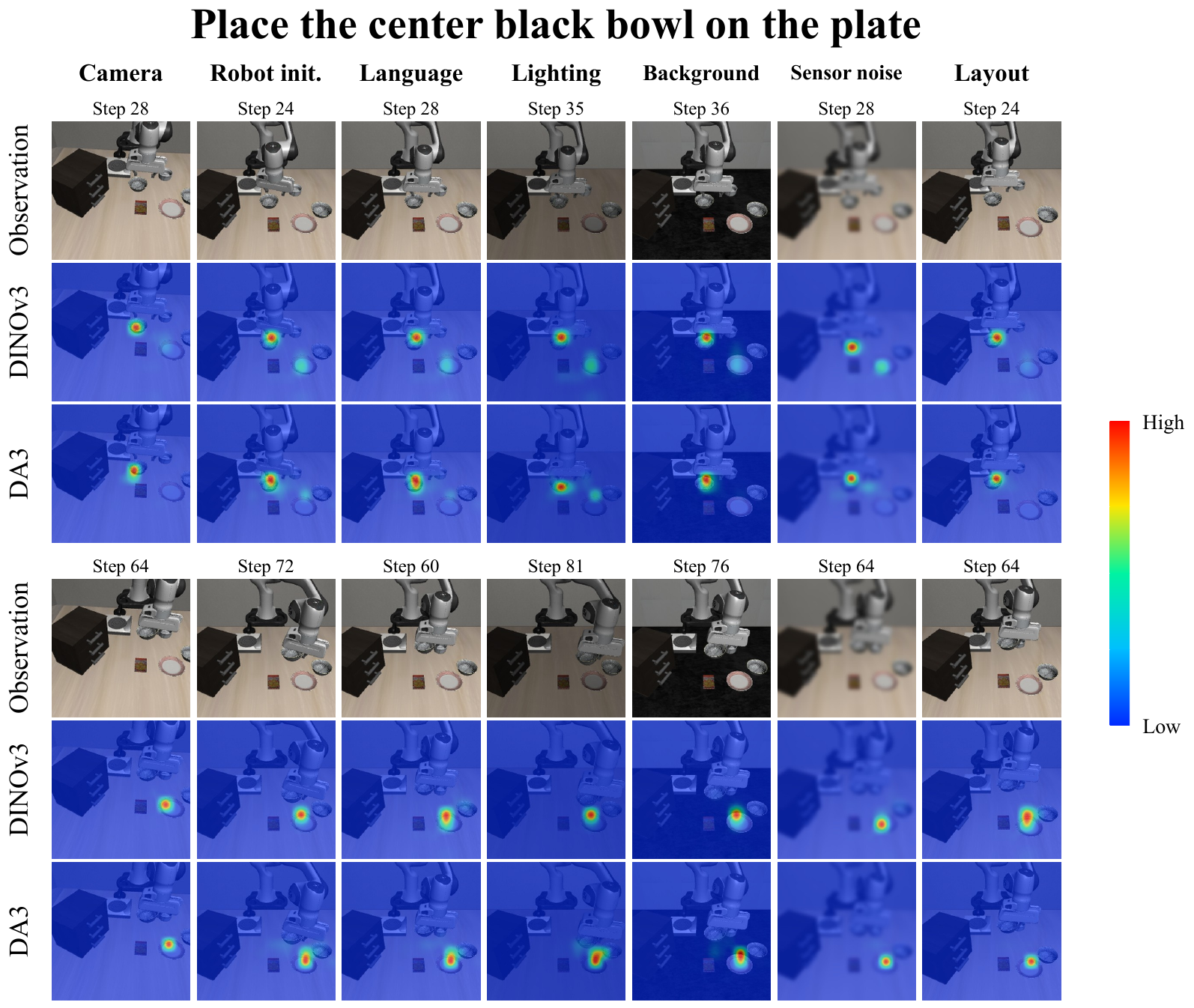}
  \caption{\textbf{Action-token attention across seven LIBERO-Plus perturbations.} Each column shows one successful rollout, with approach at the top and transport at the bottom. Warmer colors indicate higher attention within each map.}
  \label{fig:supp-attn-all}
\end{figure*}

\section{More Qualitative Results}
\label{supp:qual}

\subsection{Attention under LIBERO-Plus Perturbations}

\begin{figure}[!t]
  \centering
  \includegraphics[width=\columnwidth]{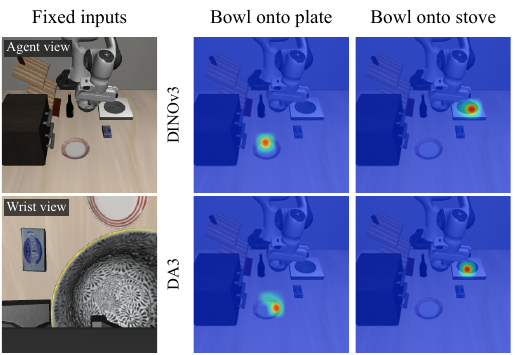}
  \caption{\textbf{Changing the destination while holding the bowl.} Both instructions use the camera views shown at left and the same robot state. The overlays show TASC attention for gripper opening in the agent view.}
  \label{fig:supp-routing}
\end{figure}

\Cref{fig:supp-attn-all} follows the same bowl-to-plate task across seven LIBERO-Plus perturbation categories. 
Before grasping, action-token attention peaks on the center bowl in both visual streams.
During transport, action-token attention shifts to the basket in both streams.
The background and sensor-noise examples show this progression under different visual conditions. 
The plate stands out against the dark tabletop in the background variant, while blur softens its outline in the sensor-noise variant. In both successful rollouts, the bowl is still visible in the gripper during transport, while the strongest response lies on the intended placement surface. This consistency suggests that action-token attention tracks the stage of the task even as the appearance of the scene changes.

\begin{figure}[!t]
  \centering
  \includegraphics[width=\columnwidth]{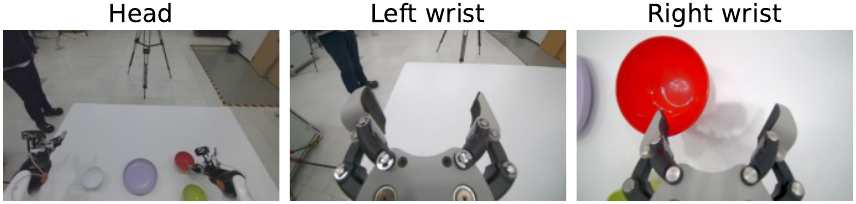}
  \caption{\textbf{The three camera inputs on the bimanual robot.}}
  \label{fig:supp-real-setup}
\end{figure}

\begin{figure*}[!tp]
  \centering
  \includegraphics[width=\textwidth,height=0.92\textheight,keepaspectratio]{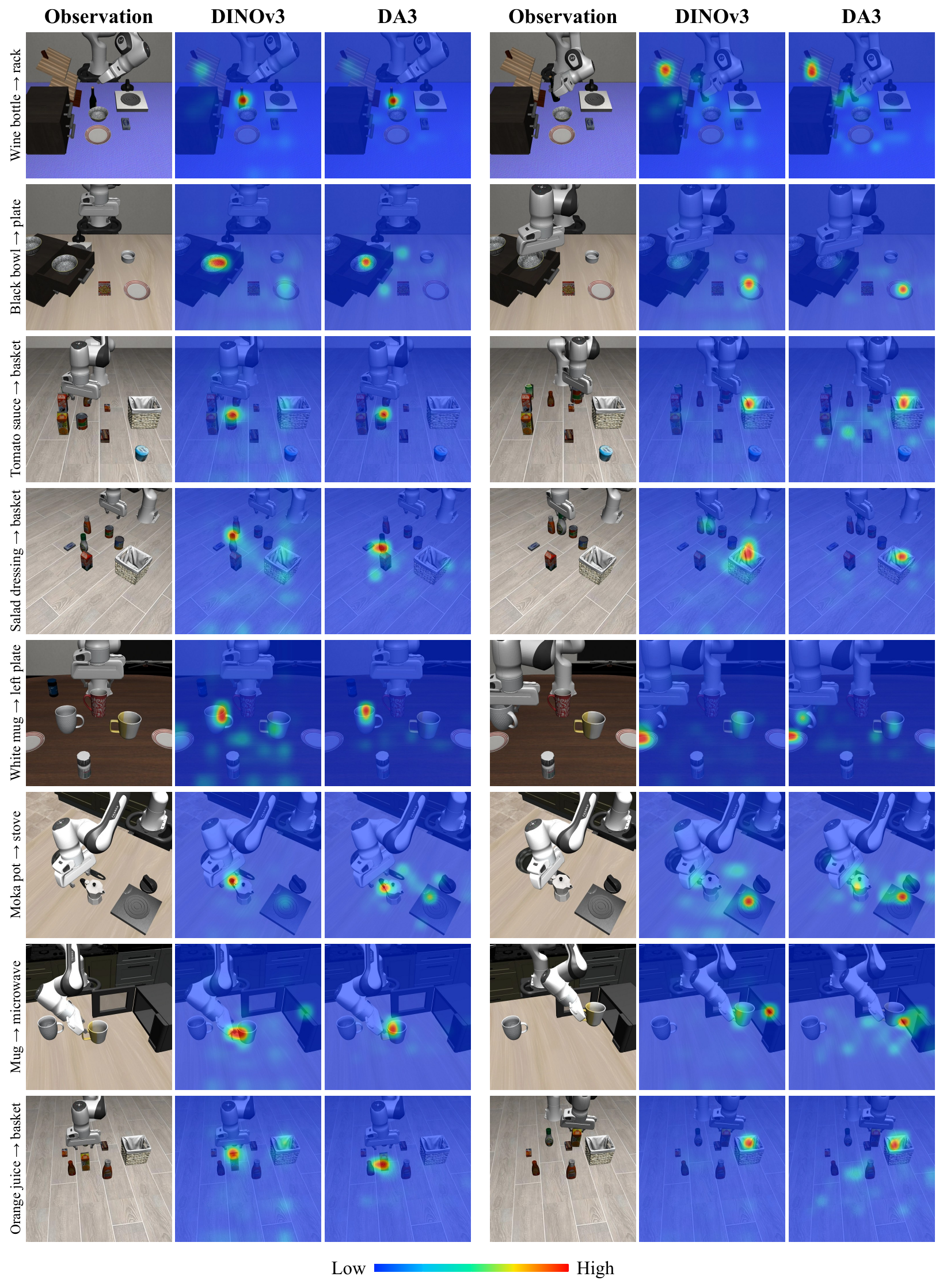}
  \caption{\textbf{Action-token attention across eight LIBERO-Plus tasks.} Each row shows one rollout before grasping (left) and during transport (right). Warmer colors indicate higher attention within each map.}
  \label{fig:supp-action}
\end{figure*}

\subsection{Changing the Placement Instruction}

In \cref{fig:supp-routing}, the robot already holds the bowl above the table, and both the plate and the stove are visible as possible destinations. 
We keep both camera views and the robot state fixed and change only the destination named in the instruction. 
Asking for the plate brings the strongest TASC response to the plate near the front of the table. 
Asking for the stove moves it to the burner beside the gripper. 
The DINOv3 and DA3 peaks fall on slightly different parts of the plate, but both move to the burner when the instruction changes. 
The placement goal thus influences which scene features TASC emphasizes before the action tokens read the compressed representation.

\subsection{Action-Token Attention on Additional Tasks}

\Cref{fig:supp-action} extends the action-token visualization in \cref{fig:qualitative_attention} to eight LIBERO-Plus tasks. The three basket tasks share a destination, while the object to pick up changes. 
During approach, the strongest response falls on the orange juice, salad dressing, or tomato sauce named in the instruction, among several items on the table. During transport, both streams attend to the basket in all three cases. 
Other tasks show the same shift with different destinations, including the rack for the wine bottle and the stove for the moka pot. The bowl task makes the timing particularly clear. 
The gripper is still near the open drawer with the bowl in hand, yet the strongest response in both streams already falls on the plate across the table.

\section{Real-world Experiments}
\label{supp:real}

\para{Robot and policy server.}
We deploy \ours{} on a G2 bimanual robot equipped with two grippers and three RGB cameras.
The head camera sees both arms and the tabletop, while a camera on each wrist provides a close-up of the corresponding gripper, as shown in \cref{fig:supp-real-setup}.
At each replanning step, a server with a single NVIDIA GeForce RTX 4090\,D GPU runs the policy on the camera observations, robot state, and task instruction and returns an action chunk for the two arms and grippers.

\para{Tasks and demonstrations.}
We train one policy on 50 demonstrations per task, 150 in total. \Cref{tab:supp-real-tasks} lists the three task instructions.

\begin{table}[t]
  \centering
  \caption{\textbf{Language instructions for the real-robot tasks.}}
  \label{tab:supp-real-tasks}
  \footnotesize
  \suppreviewtable
  \begin{tabularx}{\columnwidth}{@{}l>{\raggedright\arraybackslash}X@{}}
    \toprule
    Task & Instruction \\
    \midrule
    Stacking bowls & Stack all the bowls from the tabletop on the plate. \\
    Pouring water & Place the bowl on the plate, then pour the water from the bottle into the bowl. \\
    Cleaning up the table & Put all the items on the table into the basket. \\
    \bottomrule
  \end{tabularx}
\end{table}

\textbf{Stacking bowls.} Three bowls start at separate locations on the table, with a plate as the common target. 
The robot places the first bowl on the plate and nests the other two inside it, one at a time.

\textbf{Pouring water.} A plate sits between a bowl and an upright bottle.
The robot places the bowl on the plate with its left gripper. With its right gripper, it picks up the bottle, tilts it over the bowl to pour, and sets it upright on the table.

\textbf{Cleaning up the table.} Several loose objects lie on the tabletop beside an open basket. The robot picks up the objects one at a time and places them in the basket until the tabletop is clear.

\begin{figure*}[!t]
  \centering
  \includegraphics[width=0.87\textwidth]{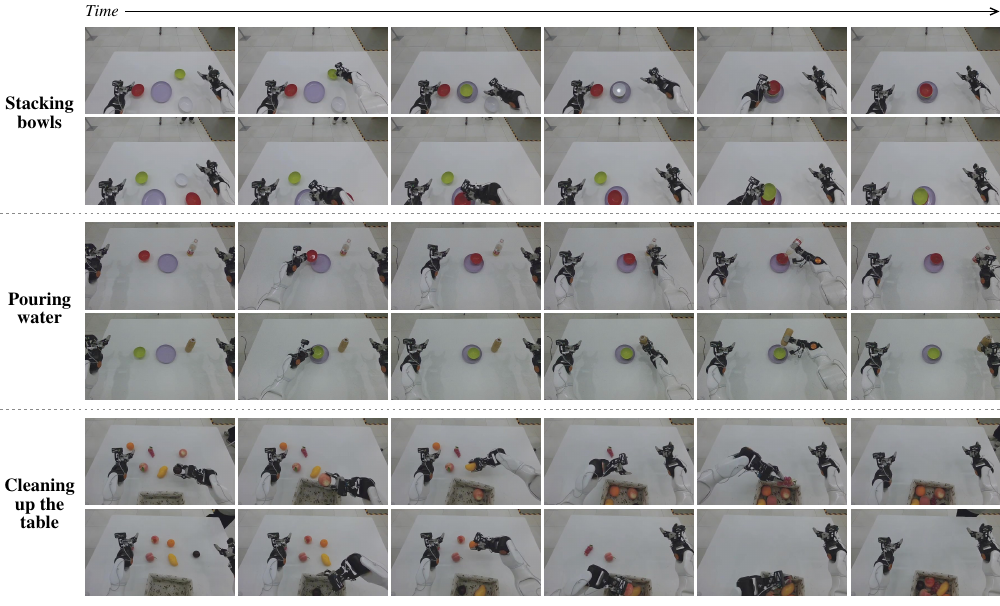}
  \caption{\textbf{Tabletop tasks from the G2 head camera.} The rows for stacking bowls and cleaning up the table show recorded demonstrations. The two rows for pouring water show policy executions on the robot. In each, the robot places a bowl on the plate and tilts the bottle over it. Frames progress from left to right.}
  \label{fig:supp-real-sequences}
\end{figure*}

\begin{figure*}[!t]
  \centering
  \includegraphics[width=0.87\textwidth]{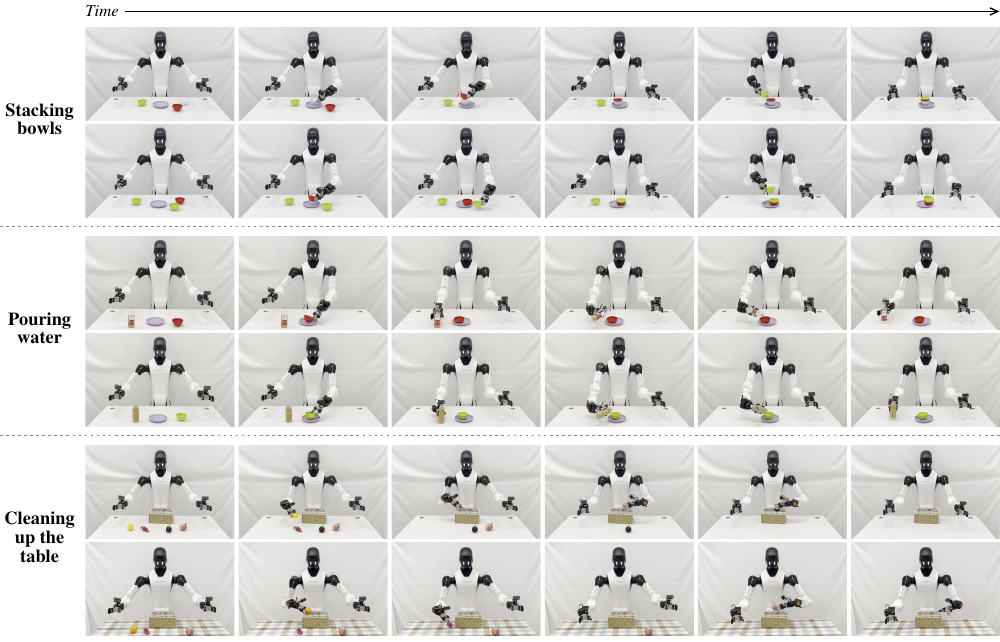}
  \caption{\textbf{Third-person views of real-robot task execution.} Each row follows one successful execution from left to right. The second example of stacking bowls uses two green bowls and one red bowl. In the second example of pouring water, the robot places the green bowl on the plate and tilts the brown bottle over it.}
  \label{fig:supp-real-third-person}
\end{figure*}

For each task, \cref{fig:supp-real-sequences} shows the head-camera view and \cref{fig:supp-real-third-person} shows two third-person executions.

\end{document}